\documentclass[journal]{IEEEtran}
\usepackage{amsmath,amssymb,amsfonts,amsthm}
\usepackage{bm}
\usepackage{graphicx}
\usepackage{booktabs}
\usepackage{multirow}
\usepackage{algorithm}
\usepackage{algpseudocode}
\usepackage[normalem]{ulem}
\usepackage{xcolor}
\usepackage{placeins}
\usepackage{cite}
\usepackage{tikz}
\usetikzlibrary{decorations.pathreplacing,patterns,calc}
\usepackage{dsfont}
\usepackage{enumitem}
\usepackage{url}
\usetikzlibrary{arrows.meta,positioning,fit,calc}
\usepackage[hidelinks]{hyperref}
\usepackage[caption=false,font=footnotesize]{subfig}

\renewcommand{\footnoterule}{%
  \kern -3pt
  \hrule width 0.4\columnwidth height 0.4pt
  \kern 2.6pt
}

\newtheorem{theorem}{Theorem}
\newtheorem{proposition}{Proposition}

\newtheorem{corollary}{Corollary}
\theoremstyle{definition}

\newcommand{\by}{\boldsymbol{y}}

\newcommand{\bx}{\boldsymbol{x}}
\newcommand{\be}{\boldsymbol{e}}
\newcommand{\bu}{\boldsymbol{u}}
\newcommand{\bv}{\boldsymbol{v}}
\newcommand{\bz}{\boldsymbol{z}}
\newcommand{\bh}{\boldsymbol{h}}

\newcommand{\bc}{\boldsymbol{c}}

\newcommand{\bnu}{\boldsymbol{\nu}}
\newcommand{\bmu}{\bm{\mu}}
\newcommand{\bvareps}{\bm{\varepsilon}}
\newcommand{\bH}{\boldsymbol{H}}
\newcommand{\bG}{\boldsymbol{G}}
\newcommand{\bP}{\boldsymbol{P}}
\newcommand{\bA}{\boldsymbol{A}}
\newcommand{\bD}{\boldsymbol{D}}
\newcommand{\bS}{\boldsymbol{S}}
\newcommand{\bL}{\boldsymbol{L}}
\newcommand{\bF}{\boldsymbol{F}}
\newcommand{\bU}{\boldsymbol{U}}
\newcommand{\bK}{\boldsymbol{K}}
\newcommand{\bI}{\boldsymbol{I}}

\newcommand{\bR}{\boldsymbol{R}}
\newcommand{\bomega}{\boldsymbol{\omega}}
\newcommand{\bxi}{\boldsymbol{\xi}}
\newcommand{\bLam}{\bm{\Lambda}}
\newcommand{\bSig}{\bm{\Sigma}}

\newcommand{\cC}{\mathcal{C}}

\newcommand{\cG}{\mathcal{G}}
\newcommand{\cV}{\mathcal{V}}
\newcommand{\cE}{\mathcal{E}}
\newcommand{\cB}{\mathcal{B}}
\newcommand{\cF}{\mathcal{F}}
\newcommand{\cW}{\mathcal{W}}
\newcommand{\cT}{\mathcal{T}}
\newcommand{\cM}{\mathcal{M}}
\newcommand{\cN}{\mathcal{N}}
\newcommand{\E}{\mathbb{E}}
\newcommand{\Prob}{\mathbb{P}}
\newcommand{\R}{\mathbb{R}}
\newcommand{\tr}{\operatorname{tr}}
\newcommand{\diag}{\operatorname{diag}}
\newcommand{\Vol}{\operatorname{Vol}}
\newcommand{\dtv}{d_{\mathrm{TV}}}

\newcommand{\err}{\mathrm{err}}
\newcommand{\ind}{\mathds{1}}

\newcommand{\bT}{\boldsymbol{T}}
\newcommand{\bJ}{\boldsymbol{J}}
\newcommand{\bC}{\boldsymbol{C}}
\newcommand{\bV}{\boldsymbol{V}}

\begin{document}

\title{Conformal Prediction for\\ Multivariate Time Series over Graphs}

\author{Sonakshi Dua,
        Sundeep Prabhakar Chepuri,
        and~Gonzalo~Mateos

\thanks{This work is supported in part by the KIAC Fintech grant and NSF under grant ECCS 2231036. Part of this work was presented at IEEE ICASSP 2026~\cite{dua2026icassp}. \emph{(Corresponding author: Sonakshi Dua).}

Sonakshi Dua and Sundeep Prabhakar Chepuri are with the Department of Electrical Communication Engineering, Indian Institute of Science, Bengaluru, India (e-mails: \{sonakshidua, spchepuri\}@iisc.ac.in).

Gonzalo Mateos is with the Department of Electrical and Computer Engineering, University of Rochester, Rochester, NY, USA (e-mail: gmateosb@ece.rochester.edu)}%
}

\maketitle


\begin{abstract}
Conformal prediction (CP) is a model-free uncertainty quantification framework that produces prediction regions with guaranteed
coverage. In this work, we study CP in forecasting tasks for multivariate time series over graphs. We
propose new graph-aware non-conformity scores whose ellipsoidal shape is estimated from
fewer residuals than nodes via graph regularization. The shape regularization is viewed as averaging over graph-informed additive and multiplicative random perturbations of the prediction residuals. Additive perturbations, which correspond to graph filtering of the prediction residuals, shrink the shape toward a graph prior, whereas multiplicative perturbations preserve correlations between nearby nodes and attenuate those between distant ones. We use the resulting scores in two novel conformal
procedures. A sliding-window scheme recomputes the prediction region from a window of the most recent
residuals. We establish its finite-sample coverage under~$m$-dependent residuals and show that the
graph reduces the variance of the estimated shape. An online algorithm recursively updates the
region with every new residual and provably yields long-run coverage for arbitrary residual
sequences. We reveal the key role of the graph in maintaining a
well-conditioned shape and in shortening the memory needed to track distributional drift.
Experiments on synthetic and real-world graph time series show reductions of up to $45\%$ in
per-dimension volume relative to graph-agnostic baselines, at comparable empirical coverage.
\end{abstract}

\begin{IEEEkeywords}
Conformal prediction, graph signal processing, multivariate time series, online learning, uncertainty quantification.
\end{IEEEkeywords}


\section{Introduction}\label{sec:intro}
\IEEEPARstart{M}{ultivariate} time series supported on the nodes of a graph arise in a wide range of timely applications, including electricity demand forecasting, traffic flow prediction, network monitoring, and epidemic modeling~\cite[Ch. 8]{kolaczyk2009book}. Modern forecasting architectures, ranging from graph neural networks combined with recurrent units (GNN-RNN) to graph transformers~\cite{li2018dcrnn,raghuvanshi2026ctdgssm,yun2019gtn}, have demonstrated considerable success in modeling such data for forecasting tasks. Yet, accurate point forecasts alone are often insufficient for reliable decision making. For instance, managing electricity distribution, rerouting traffic, or allocating hospital beds across regions must account not only for predicted values but also for the uncertainty in the entire network state. This motivates the need for \emph{prediction regions} for graph signals with coverage guarantees.
\vspace{2pt}

\noindent\textbf{Related works and the research gap.} Conformal prediction~(CP) provides a principled model-agnostic and
distribution-free framework for constructing statistically valid prediction regions under exchangeability, i.e., when observation's joint distribution is invariant to permutations~\cite{angelopoulos2023gentle}. Given a pre-trained predictive model and a so-termed non-conformity score, CP uses held out calibration data to determine a threshold that ensures a new outcome is covered by the prediction region with probability at least $1-\alpha$; see Section \ref{ssec:cp_prelim}. However, temporal dependence and distributional drift often violate the exchangeability assumption, motivating a growing body of work on CP in sequential settings. Weighted CP accommodates distribution shifts~\cite{barber2023beyond}, while EnbPI~\cite{xu2021enbpi} and SPCI~\cite{xu2023spci} construct sequential prediction intervals using historical residuals. Adaptive conformal inference (ACI) and its extensions adjust the miscoverage level or calibration threshold online, offering long-run coverage guarantees even under arbitrary data sequences~\cite{gibbs2021aci,angelopoulos2024decaying}. 

For $N$-dimensional multivariate time series, an added challenge is to ensure simultaneous coverage across all coordinates without compromising the regions' efficiency. Naive approaches construct separate prediction intervals for each variable, and then adjust the marginal coverage levels to guarantee simultaneous coverage. Such intervals tend to be excessively large and they ignore the dependences between dimensions. A more efficient alternative is to construct joint prediction regions that contain the entire output vector with a user-defined probability. 
Existing methods include ellipsoidal prediction sets based on the Mahalanobis score~\cite{messoudi2022ellipsoidal,xu2024multidimspci}, as well as copulas~\cite{sun2024copula}, and normalizing flows~\cite{lee2026flow}. However, when these multivariate outputs correspond to network nodes, their dependencies are often shaped by the underlying graph topology. Exploiting this graph-induced structure is thus essential for constructing efficient joint prediction regions. 

Noteworthy graph-aware CP methods primarily address static node-level prediction tasks through score diffusion~\cite{zargarbashi2023daps}
or graph-based corrections to predictive models~\cite{huang2023cfgnn,clarkson2023distribution}. Gaussian processes have recently been integrated with CP for sequential node predictions in a semi-supervised setting~\cite{xu2026conformalized}. These, however, do not address uncertainty quantification for time series over graphs. 
Therefore, here we ask \textit{how to exploit (graph) structure to construct efficient joint prediction regions for time series over graphs with certified distribution-free coverage?}\vspace{2pt}

\noindent\textbf{Overview of methodological innovations.} We address this cardinal question by developing a CP framework with graph-aware ellipsoidal prediction regions; see Section \ref{sec:problem} for a formal problem statement. We introduce a graph-aware scalar non-conformity score based on the Mahalanobis
distance by incorporating graph information through its shape matrix.
While calibration of the scalar scores determines the radius of the ellipsoid, the graph-aware shape matrix delineates its geometry. 

The present work markedly extends our conference precursor~\cite{dua2026icassp}, wherein graph information enriched the non-conformity score by filtering the prediction residuals.  
However, the Mahalanobis score is invariant under invertible graph filtering when the mean and covariance estimators are equivariant (Proposition \ref{prop:invariance}), leaving the prediction region unchanged and with no reduction of its volume. Moreover, the sample covariance in the Mahalanobis score is singular whenever it is estimated from fewer prediction residuals than the number of graph nodes. Both limitations motivate incorporating the graph structure through the regularization of the shape matrix rather than through residual filtering alone.
To this end, in Section~\ref{sec:score}, we develop novel non-conformity scores through a unified view of graph regularization for covariance estimation (see Section~\ref{ssec:reg_cov_prelim}), which is based on random perturbations of predictive model residuals.
So-termed additive perturbations, which are closely related to graph filtering of
the prediction residuals, regularize the sample covariance with a graph prior, whereas multiplicative perturbations retain the covariances between nearby nodes and attenuate those between distant nodes, which are typically weak and hence dominated by estimation noise when only few residuals are available.

To account for \emph{evolving residual statistics}, in Section~\ref{sec:window} we consider a sliding-window setting in which a batch of recent residual observations is split to estimate the shape matrix and to calibrate the non-conformity scores. Shorter windows enable faster adaptation to distribution shift but provide fewer observations to estimate cross-node dependencies. By exploiting graph structure, the proposed construction reduces estimation variability, facilitating
efficient prediction regions even when residual samples are at a premium.
When streaming residual observations arrive one at a time, the window can be replaced by online recursive updates (Section~\ref{sec:online}). This way, the shape matrix and the calibration threshold are updated with every new residual, and the effective memory of the estimator determines how much information from past observations is retained. 
We bound the tracking error of the shape matrix by a variance term and a lag term, and show that incorporating graph structure reduces the variance, so that a shorter memory, and hence faster adaptation, incurs no accuracy penalty. Taken together, these two settings demonstrate the added value of graph information
towards constructing efficient prediction regions under limited and evolving residual
observations.
\vspace{2pt}

\noindent\textbf{Contributions.} 
In essence, this work offers several significant advances to uncertainty quantification for graph signal forecasting.
\begin{itemize}
\item \emph{Graph-aware non-conformity score.}
    We develop graph-aware non-conformity scores from a unified view of regularization in covariance estimation, incorporating graph structure into the geometry of ellipsoidal prediction regions. 
\item \emph{Sliding-window setting.} We develop a sliding-window
procedure that optimizes the graph-aware shape matrix parameters
by minimizing the prediction-region volume on the estimation
block and calibrates the radius on a separate block. We establish
coverage guarantees under $m$-dependent residuals, quantifying
the effects of temporal dependence, distribution shift, and
finite-sample calibration. A shape-error bound reveals how graph
locality reduces estimation variance in data-limited settings~(Theorem~\ref{thm:window}).

\item \emph{Online setting.} We develop an online scheme that
recursively adapts the geometry and radius without storing past
residuals. We establish long-run coverage for arbitrary residual
sequences and show that graph regularization bounds the shape
matrix eigenvalues away from zero, obviating ridge regularization.
A graph-dependent shape-error bound under time-varying residual
covariances reveals how graph structure reduces the memory needed
to track distribution shifts (Theorem~\ref{thm:online} and  Corollary~\ref{cor:invertible}).

\item \emph{Experimental evaluation.}
    Through controlled synthetic experiments and comprehensive evaluation on five real-world graph time series, in Section~\ref{sec:experiments} we demonstrate that the graph-aware prediction regions attain the nominal coverage with smaller volume than graph-agnostic baselines, particularly in data-limited regimes.
\end{itemize}
\vspace{2pt}

\noindent\textbf{Notational conventions.}
We use lowercase (uppercase) boldface letters for
vectors (matrices) and calligraphic letters for sets.
The all-ones vector is $\mathbf{1}$ and $\bJ=\mathbf{1}\mathbf{1}^\top$, while $\circ$ denotes entrywise Hadamard product, $|\cdot|$ is applied entrywise for vectors, $\|\cdot\|_2$ and $\|\cdot\|_F$ are the spectral (Euclidean
for vectors) and Frobenius norms, respectively.
The operators $\lambda_{\min}(\cdot)$ and
$\lambda_{\max}(\cdot)$ denote the extreme eigenvalues
of a symmetric matrix, $\diag(\cdot)$ denotes a diagonal
matrix or the diagonal of a matrix, and
$\mathds{1}\{\cdot\}$ is the indicator function. An ellipsoid in $\R^N$ with center $\bc\in\R^N$, shape matrix $\bK\succ\boldsymbol{0}$, and squared radius $r>0$ is denoted as
$
\cB(r,\bc,\bK):=
\left\{\bx\in\R^N:
(\bx-\bc)^\top\bK^{-1}(\bx-\bc)\leq r
\right\}.
$
The volume of this ellipsoid is 
$\Vol(\cB(r,\bc,\bK)) = V_N\,r^{N/2}\det(\bK)^{1/2}$, 
where $V_N$ is the volume of the unit ball in $\R^N$.
For random variables with cumulative distribution functions (CDFs) $F$ and $G$,
$\dtv(F,G)$ denotes the total variation distance between their distributions.
\vspace{-3pt}


\section{Preliminaries}\label{sec:prelim}

\subsection{Graph Signals and Filters}

Consider an undirected graph $\cG=(\cV,\cE)$ with no self-loops, where $\cV$ is the set of $N$ nodes and $\cE\subseteq\cV\times\cV$ is the set of edges. Let $\bA\in\R_+^{N\times N}$ be the symmetric and hollow adjacency matrix, and let $\bD=\diag(\bA\mathbf{1}) \in\R^{N\times N}$ be the diagonal degree matrix. The neighborhood of node $i\in\cV$ is $\cN_i:=\{j\in\cV:A_{ij}\neq 0\}$. We represent $\cG$ by the normalized adjacency matrix $\bS:=\bD^{-1/2}\bA\bD^{-1/2}$ and write $\bS=\bU\bLam\bU^\top$ with $\bLam=\diag(\lambda_1,\ldots,\lambda_N)$ and orthonormal $\bU$. 
The normalized Laplacian is $\bL:=\bI-\bS$, with eigenvalues in $[0,2]$.
A graph signal $x:\mathcal{V}\to\mathbb{R}$ is represented by a vector $\bx\in\mathbb{R}^N$, with $x_i$ denoting the signal value at node $i\in\cV$.

A graph filter~\cite{sandryhaila2013dsp} is a matrix polynomial $\bH=\sum_{l=0}^{L-1}\tau_l\bS^l$, where $L$ is the order of the filter with coefficients $\tau_l$. For instance, a first-order graph filter is given by
\begin{equation}\label{eq:firstorder}
\bH_\tau=(1-\tau)\bI+\tau\bS=\bI-\tau\bL,
\end{equation}
which is invertible for every $\tau<1/2$. For $\tau\in(0,1/2)$, the filtering operation $\bH_\tau \bx$ acts as a low-pass filter that averages node $i$'s signal $x_i$ with $\{x_j:j\in\cN_i\}$, for all $i\in\cV$. Applying a first-order low-pass filter repeatedly, say $K$ times, spreads and aggregates information over $K$ hops. With $\tau=\beta/K$, letting $K\to\infty$ yields the diffusion (heat) kernel
\[
\left(\bI-\frac{\beta}{K}\bL\right)^K \xrightarrow[K\to\infty]{} e^{-\beta\bL},
\]
which is a graph filter with diffusion rate $\beta\geq0$. Let $\bG_\beta:=e^{-\beta\bL/2}$. If $\bnu$ is white noise, the diffused signal $\bG_\beta\bnu$ has covariance $\bG_\beta^2=e^{-\beta\bL}$. We define the normalized matrix
\begin{equation}\label{eq:heatcorr}
\bC_\beta=\bD_\beta^{-1/2}\bG_\beta^2\bD_\beta^{-1/2} \succ {\bf 0},\qquad \bD_\beta=\diag(\bG_\beta^2),
\end{equation}
which has unit diagonal entries.

\subsection{Conformal Prediction}\label{ssec:cp_prelim}
Suppose a pre-trained model $\cM$ produces a prediction $\cM(\bx)$ of an unknown response $\by$. CP constructs prediction sets using a non-conformity
score $s(\bx,\by)$, which quantifies the deviation of the
observed response from the model's prediction. The score choice determines geometry of the resulting prediction regions. For instance, a common choice for scalar prediction $\hat{y} = \cM(\bx)$ is the absolute residual $s(\bx,y)=|\cM(\bx)-y|$. For \emph{multivariate} prediction, the squared Mahalanobis distance can be used~\cite{messoudi2022ellipsoidal}, i.e.,
\begin{equation}\label{eq:mahalanobis}
s(\bx,\by)= (\bvareps - \bar{\bvareps})^\top \hat{\bSig}^{-1} (\bvareps - \bar{\bvareps}),
\end{equation}
where $\bar{\bvareps}$ and $\hat{\bSig}$ are the mean and covariance estimates of the vector residual $\bvareps= \by-\hat{\by}$.\vspace{2pt}

\noindent\textbf{Split CP.} Given a pre-trained model $\cM$, a non-conformity score $s(\bx,\by)$, and
a miscoverage level $\alpha$, split CP requires calibration data $\{(\bx_i,\by_i)\}_{i=1}^C$, which is not
used for training. The scores $s_1,\ldots,s_C$ are evaluated on the calibration instances to
determine a quantile threshold $\hat{q}$, which is the $\lceil(1-\alpha)(C+1)\rceil$-th smallest
calibration score~\cite{angelopoulos2023gentle}. Then the prediction set for a test point
$\bx_{\text{test}}$, whose output $\by_{\text{test}}$ is not known, is given by
\begin{equation}\label{eq:prediction_set}
\cC{\color{teal}_\alpha}(\bx_{\text{test}})=\{\by:s(\bx_{\text{test}},\by)\leq\hat q\}.
\end{equation}
If the calibration and test pairs are exchangeable, then
\[\Prob(\by_{\text{test}}\in\cC{_\alpha}(\bx_{\text{test}}))\geq1-\alpha,\] and the coverage is at most
$1-\alpha+1/(C+1)$ when the scores are almost surely
distinct~\cite{angelopoulos2023gentle}. Efficiency is desirable, meaning that the
prediction regions are as small as possible. 

Coverage results without exchangeability are also available; see, e.g.,~\cite{barber2023beyond}. 
For time series with split CP, these guarantees have been specialized to temporally dependent ($\beta$-mixing) data~\cite{oliveira2024split}, where the coverage loss is controlled by the strength of the dependence and the size of the calibration set. A special case is
$m$-dependence~\cite{hoeffding1948central}, in which observations more than $m$ steps apart are
independent. This setting is natural for forecasting, since the errors of optimal $h$-step-ahead predictions
are at most $(h-1)$-dependent, 
and we use it in
Section~\ref{sec:window} to obtain coverage bounds with explicit constants.\vspace{2pt}

\noindent\textbf{Online CP.}
In online CP, observations arrive sequentially. At each time step $t$, a prediction set $\cC_t{(\alpha)} := \cC{_\alpha}(\bx_t)$ is constructed using the information available up to time $t-1$. Let 
$
\text{err}_t := \mathds{1}\{y_t\notin\cC_t{(\alpha)}
$
denote the miscoverage indicator. The goal is to control the long-run miscoverage rate
\begin{equation}\label{eq:online_coverage}
\limsup_{T\rightarrow\infty}
\frac{1}{T}\sum_{t=1}^T \text{err}_t
\leq \alpha,
\end{equation}
at given level $\alpha\in (0,1)$. Since there is no batch of calibration points, online CP methods also adapt to distribution shift either by directly tracking the threshold $q_t$~\cite{angelopoulos2024decaying} or by adapting the level $\alpha_t$~\cite{gibbs2021aci, gibbs2024dtaci}.

\subsection{Regularized Covariance Estimation}\label{ssec:reg_cov_prelim}
When the number of samples $C$ to estimate an $N \times N$ covariance matrix is comparable to or smaller than ambient dimension $N$ (e.g., the number of graph nodes), the sample covariance may be poorly conditioned or singular. Classical remedies regularize the covariance by shrinking it towards a diagonal matrix~\cite{ledoit2004well,schafer2005shrinkage} or a relevant prior. This could be alternatively understood by perturbing the samples with noise and viewing the second-moment matrix of the perturbed samples as the regularized covariance estimate. 
Let $\bvareps_1,\ldots,\bvareps_C$ be samples (e.g., residuals) with sample mean
$\bar{\bvareps}$ and sample covariance
$\hat{\bSig}=\frac{1}{C}\sum_{i=1}^C(\bvareps_i-\bar{\bvareps})(\bvareps_i-\bar{\bvareps})^\top$.
Conditioned on $\bvareps_1,\ldots,\bvareps_C$, let $\bu$ and $\bv$ be independent random
vectors with $\mathbb{E}[\bu\bu^\top]=\bT \succ {\bf 0}$, $\mathbb{E}[\bv]=\mathbf{0}$, and
$\mathbb{E}[\bv\bv^\top]=\bP \succ {\bf 0}$, where $\bT$ and $\bP$ may
depend on the samples through $\hat{\bSig}$.
Using independent copies $(\bu_i,\bv_i)$, one per sample $\bvareps_i$, define the perturbed samples
\[
\tilde{\bvareps}_i=\bu_i\circ(\bvareps_i-\bar{\bvareps})+\bv_i,
\] 
where $\bu_i$ and $\bv_i$ are
multiplicative and additive perturbations, respectively. We define the regularized covariance
estimate as the expected second-moment matrix of the perturbed samples, which is
\begin{equation}\label{eqn:perturbed}
  \bK:=\mathbb{E}\left[\frac{1}{C}\sum_{i=1}^{C}\tilde{\bvareps}_i\tilde{\bvareps}_i^\top
  \,\middle|\,\bvareps_1,\ldots,\bvareps_C\right]=\bT\circ\hat{\bSig}+\bP .
\end{equation}

Judicious design of multiplicative and additive perturbation models can facilitate incorporating structural (e.g., graph) information into the residuals' covariance estimate.
In Section~\ref{sec:score}, we pursue this idea to construct graph-regularized covariance matrices that we then use to obtain new non-conformity scores by following the Mahalanobis recipe in \eqref{eq:mahalanobis}.



\section{Problem Statement}\label{sec:problem}
Consider forecasting from time-series data over a graph. The graph $\cG$ is static, while the graph signals $\bx_t \in \mathbb{R}^N$ evolve with time $t$. Let $\cG_t=(\bx_t,\cG)$ denote the data at time $t$, and let $\by_t\in\R^N$ be the prediction target, e.g., $\by_t=\bx_{t+1}$ for one-step-ahead forecasting. The joint distribution $P_t$ of $(\bx_t,\by_t)$ may also evolve over time, leading to distributional drift, i.e., $P_t \neq P_s$ for $t \neq s$.  Suppose a pre-trained sequential model $\cM$, e.g., a GNN-RNN or a graph transformer, yields the point estimate $\hat\by_t=\cM(\cG_t)$ and define the residual
\begin{equation}\label{eq:resid}
\bvareps_t(\by_t):=\by_t-\cM(\cG_t).
\end{equation}
Let $\cF_{t-1}$ denote the information available before $\by_t$ is revealed, which includes $\hat\by_t$ and the residual sequence $\{\bvareps_i\}_{i<t}$.\vspace{2pt}

\noindent\textbf{Problem formulation.} Given a user-prescribed miscoverage level $\alpha\in(0,1)$, we seek $\cF_{t-1}$-measurable ellipsoidal prediction regions $\cC_t(\alpha)\subseteq\R^N$ of the form
\begin{equation}\label{eq:region}
\cC_t(\alpha)=\hat\by_t+\cB\big(q_t,\bar{\bvareps}_t,\bK_t\big),
\end{equation}
with center $\bar{\bvareps}_t$, shape $\bK_t\succ\boldsymbol{0}$, and radius $q_t$, that: (i) contain $\by_t$ with probability close to $1-\alpha$; and (ii) have small (i.e., efficient) volume  $\Vol(\cC_t(\alpha))$. Equivalently, we are after $\cC_t(\alpha)=\{\by:s_t(\by)\leq q_t\}$ with the squared Mahalanobis score 
\begin{equation}\label{eq:graph_score}
s_t(\by)=(\bvareps_t(\by)-\bar{\bvareps}_t)^\top\bK_t^{-1}(\bvareps_t(\by)-\bar{\bvareps}_t).
\end{equation}

We consider two regimes:
\begin{itemize}
\item \emph{Sliding window.} At each time $t$, only the $w$ most recent residuals are available. The goal is to obtain the marginal guarantee $\Prob(\by_t\in\cC_t(\alpha))\geq1-\alpha$ under exchangeability, together with a quantifiable degradation under drift.

\item \emph{Online.} At each time $t$, only the most recent residual is available (i.e., $w=1$), and the information from the past residuals is retained through recursive updates. The goal is to construct $\cC_t(\alpha)$ satisfying the long-run coverage guarantee~\eqref{eq:online_coverage}, without explicitly storing $\{\bvareps_i\}_{i<t}$.
\end{itemize}
\vspace{2pt}

\noindent\textbf{Positioning.}  The shape or the precision matrix $\bK_t$ is typically computed from the sample covariance matrix,  
which is singular or noisy when $w<N$, and existing ellipsoidal CP for time series~\cite{xu2024multidimspci} do not account for the underlying graph structure. To bridge these gaps, we seek answers to the following pressing questions: (Q1) how should one
estimate $\bK_t$ from $w < N$ residuals so that $\cC_t$ is small?; (Q2) whether and how (i.e., through the residuals or through $\bK_t$) should one incorporate the structural information in
$\cG$?; and (Q3) what coverage holds when $\bK_t$ and $q_t$ vary over time? Section~\ref{sec:score} addresses (Q1)--(Q2), while
Sections~\ref{sec:window} and \ref{sec:online} address (Q3).

\begin{figure}[t]
    \vspace{-10pt}
    \centering
    \subfloat[]{%
        \includegraphics[width=0.49\linewidth]
        {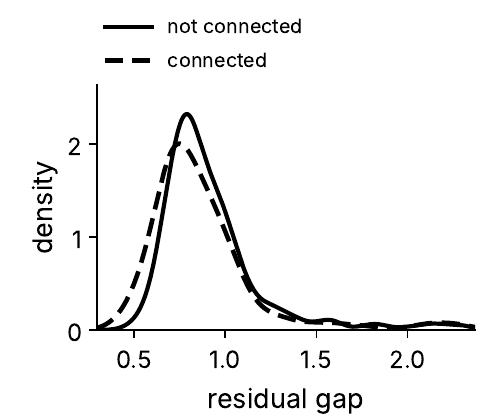}%
        \label{fig:residual_gap}}
    \hfill
    \subfloat[]{%
        \includegraphics[width=0.49\linewidth]
        {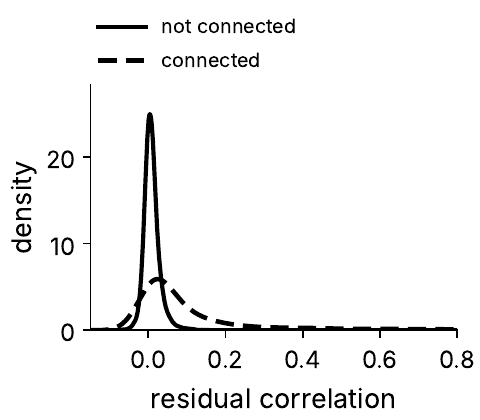}%
        \label{fig:motivation}}
    \caption{Graph-induced structure of forecasting residuals on PEMS-BAY~\cite{he2025traffic}:
    (a) smaller pairwise residual gaps
    between connected nodes indicate smoothness over the graph; and (b) connected nodes tend to exhibit higher residual correlations
    than non-connected nodes.}
    \label{fig:residual_structure}
\end{figure}



\section{Graph-Aware non-conformity Scores}\label{sec:score}

The choice of the non-conformity score $s_t(\by)$ plays a crucial role in determining the geometry and
efficiency of the resulting CP regions. A Mahalanobis region is efficient when its shape
$\bK_t$ is close to the residual covariance $\bSig_t$, as an inaccurate shape must be compensated
by a larger radius to attain the same coverage. With fewer residuals than nodes to estimate the
shape, the sample covariance must be regularized. Shrinkage toward a diagonal matrix
discards all cross-node correlations. However, forecast errors on graphs often stem from local
interactions the model misses, and the residual correlations tend to be large between nearby
nodes and small between distant ones. Thus, we contend that $\cG$ offers a blueprint to best pinpoint which sample correlations can be shrunk. For instance, Fig.~\ref{fig:motivation} compares the
distributions of pairwise residual correlations for directly connected and non-connected node
pairs in the PEMS-BAY dataset~\cite{he2025traffic}. Apparently, strong residual correlations are more
prevalent among connected nodes. Adopting the perturbation perspective of Section~\ref{ssec:reg_cov_prelim} to capitalize on these structural insights, next we propose two graph-aware constructions of the shape matrix in~\eqref{eq:graph_score}.

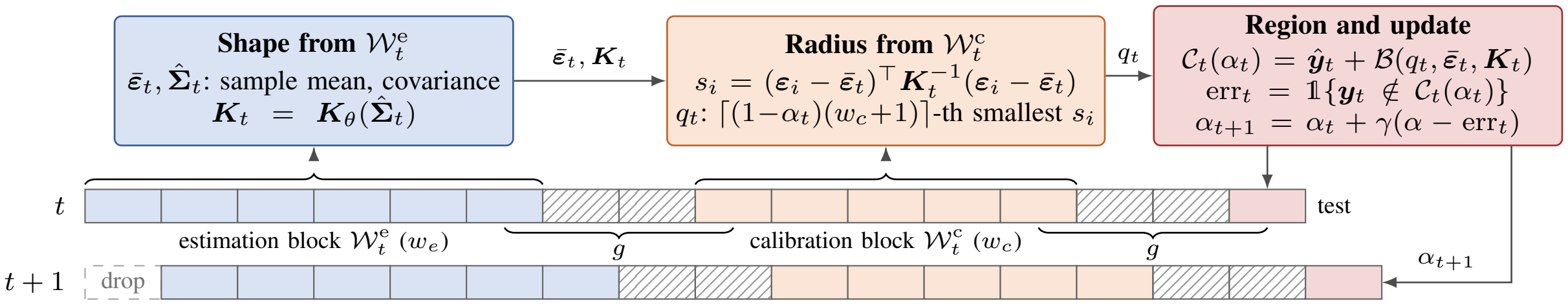
\begin{figure*}[t]
\centering
\providecommand{\bvareps}{\bm{\varepsilon}}
\providecommand{\bK}{\mathbf{K}}
\providecommand{\bSig}{\bm{\Sigma}}
\providecommand{\by}{\mathbf{y}}
\providecommand{\bc}{\mathbf{c}}
\providecommand{\bI}{\mathbf{I}}
\providecommand{\bdelta}{\bm{\delta}}
\providecommand{\cB}{\mathcal{B}}
\providecommand{\cC}{\mathcal{C}}
\providecommand{\cW}{\mathcal{W}}
\providecommand{\err}{\mathrm{err}}
\providecommand{\ind}{\mathbf{1}}
\definecolor{cEst}{RGB}{66,114,196}   
\definecolor{cCal}{RGB}{237,125,49}   
\definecolor{cTst}{RGB}{200,60,60}    
\tikzset{
  every node/.style={font=\footnotesize},
  box/.style={draw=#1!80!black, fill=#1!20, rounded corners=2pt, line width=0.5pt,
              inner sep=2.5pt, align=center},
  link/.style={-latex, line width=0.5pt, draw=black!70},
  lbl/.style={font=\scriptsize},
  cellE/.style={draw=black!60, fill=cEst!20},
  cellC/.style={draw=black!60, fill=cCal!20},
  cellT/.style={draw=black!60, fill=cTst!20},
  cellU/.style={draw=black!60, pattern=north east lines, pattern color=black!40},
  cellD/.style={draw=black!35, dashed},
  brc/.style={decorate, decoration={brace, amplitude=3pt}, line width=0.5pt},
}
\begin{tikzpicture}[x=0.78cm, y=1cm]
\def\h{0.34}
\node[anchor=east] at (-0.1,\h/2) {$t$};
\foreach \i in {0,...,5}  \draw[cellE] (\i,0) rectangle ++(1,\h);
\foreach \i in {6,7}      \draw[cellU] (\i,0) rectangle ++(1,\h);
\foreach \i in {8,...,12} \draw[cellC] (\i,0) rectangle ++(1,\h);
\foreach \i in {13,14}    \draw[cellU] (\i,0) rectangle ++(1,\h);
\draw[cellT] (15,0) rectangle ++(1,\h);
\draw[brc] (8.5,-0.05) -- (5.5,-0.05) node[midway, below=1.5pt, lbl] {$g$};
\node[lbl] at (3,-0.2) {estimation block $\cW_t^{\rm e}$ ($w_e$)};
\node[lbl] at (10.5,-0.2) {calibration block $\cW_t^{\rm c}$ ($w_c$)};
\draw[brc] (15.5,-0.05) -- (12.5,-0.05) node[midway, below=1.5pt, lbl] {$g$};
\node[anchor=west, lbl] at (16.0,\h/2) {test};
\begin{scope}[yshift=-0.78cm]
\node[anchor=east] at (-0.1,\h/2) {$t+1$};
\draw[cellD] (0,0) rectangle ++(1,\h);
\node[text=black!55, lbl] at (0.5,\h/2) {drop};
\foreach \i in {1,...,6}  \draw[cellE] (\i,0) rectangle ++(1,\h);
\foreach \i in {7,8}      \draw[cellU] (\i,0) rectangle ++(1,\h);
\foreach \i in {9,...,13} \draw[cellC] (\i,0) rectangle ++(1,\h);
\foreach \i in {14,15}    \draw[cellU] (\i,0) rectangle ++(1,\h);
\draw[cellT] (16,0) rectangle ++(1,\h);
\end{scope}
\node[box=cEst, text width=3.9cm, minimum height=1.32cm, anchor=south] (E) at (3,0.78) {%
  \textbf{Shape from} $\cW_t^{\rm e}$\\[1pt]
  $\bar{\bvareps}_t,\hat\bSig_t$: sample mean, covariance\\
  $\bK_t=\bK_\theta(\hat\bSig_t)$};
\node[box=cCal, text width=4.3cm, minimum height=1.32cm, anchor=south] (C) at (10.5,0.78) {%
  \textbf{Radius from} $\cW_t^{\rm c}$\\[1pt]
  $s_i=(\bvareps_i-\bar{\bvareps}_t)^\top\bK_t^{-1}(\bvareps_i-\bar{\bvareps}_t)$\\
  $q_t$: $\lceil(1-\alpha_t)(w_c+1)\rceil$-th smallest $s_i$};
\node[box=cTst, text width=4.0cm, minimum height=1.32cm, anchor=south west] (T) at (14.0,0.78) {%
  \textbf{Region and update}\\[1pt]
  $\cC_t(\alpha_t)=\hat\by_t+\cB(q_t,\bar{\bvareps}_t,\bK_t)$\\
  $\err_t=\ind\{\by_t\notin\cC_t(\alpha_t)\}$\\
  $\alpha_{t+1}=\alpha_t+\gamma(\alpha-\err_t)$};
\draw[link] (E.east |- C.west) -- node[above, lbl] {$\bar{\bvareps}_t,\bK_t$} (C.west);
\draw[link] (C.east |- T.west) -- node[above, lbl] {$q_t$} (T.west);
\draw[brc] (0,\h+0.05) -- (6,\h+0.05);
\draw[link] (3,\h+0.42) -- (E.south -| 3,0);
\draw[brc] (8,\h+0.05) -- (13,\h+0.05);
\draw[link] (10.5,\h+0.42) -- (C.south -| 10.5,0);
\draw[link, latex-] (15.5,\h) -- (T.south -| 15.5,0);
\draw[link] (T.south -| 18.7,0) |- (17,-0.78+\h/2) node[pos=0.75, above, lbl] {$\alpha_{t+1}$};
\end{tikzpicture}
\caption{Sliding-window graph-aware ellipsoids (Algorithm~\ref{alg:window}). The
estimation block $\cW_t^{\rm e}$ determines the shape of the region, and hence its volume, and the
calibration block $\cW_t^{\rm c}$ determines its radius, and hence its coverage. Gap residuals are unused, and at time $t+1$ both blocks advance by one step.}
\label{fig:sliding_window}
\end{figure*}
\subsection{Residual Filtering as Additive Graph Perturbations}\label{subsec:additive}

Forecasting residuals often retain dependencies induced by~$\cG$. As shown in Fig.~\ref{fig:residual_gap}, connected nodes exhibit smaller pairwise residual differences than non-connected ones (i.e., the residual signal is smooth). Motivated by this observation, the conference precursor~\cite{dua2026icassp} employed graph filtering [cf. $\bH_\tau$ in \eqref{eq:firstorder}] to embed this latent structure into non-conformity scores for enhanced efficiency. Here, we revisit residual filtering in the context of the Mahalanobis score~\eqref{eq:graph_score} and examine its interplay with the shape matrix. To this end, we employ the invertible diffusion filter $\bG_\beta:=e^{-\beta\bL/2}$, whose receptive field extends beyond one-hop neighborhoods.

Denote the filtered residuals as $\boldsymbol{e}_i=\bG_\beta\bvareps_i$, whose
sample covariance is given by $\bG_\beta\hat\bSig\bG_\beta$. With fewer
residuals than nodes, $\bG_\beta\hat\bSig\bG_\beta$ and $\hat\bSig$ are singular and must be
regularized.  
Going back to our discussion in Section~\ref{ssec:reg_cov_prelim}, let
\[
\bu=\sqrt{1-\rho}\,\mathbf{1} \quad \text{ and } \quad \bv=\sqrt{\rho}\,\sigma\bD_\beta^{-1/2}\bG_\beta\bnu 
\]
with
$\sigma>0$, $\rho\in[0,1]$, and white noise $\bnu$, to obtain the filtered perturbed residuals
\begin{equation}\label{eq:filtered_model}
\bG_\beta\tilde{\bvareps}_i=\sqrt{1-\rho}\,\bG_\beta(\bvareps_i-\bar{\bvareps})+\sqrt{\rho}\,\sigma\bG_\beta\bD_\beta^{-1/2}\bG_\beta\bnu_i.
\end{equation}
The second-moment matrix of~\eqref{eq:filtered_model} is the regularized covariance $\hat\bSig_{\cG}=(1-\rho)\bG_\beta\hat\bSig\bG_\beta+\rho\sigma^2\bG_\beta\bC_\beta\bG_\beta$, with $\bC_\beta$ defined in \eqref{eq:heatcorr}. The shape matrix in the residual domain becomes
\begin{equation}\label{eq:additive_shape}
{\bK}_{\theta,{\rm a}}=\bG_\beta^{-1}\hat\bSig_{\cG}\bG_\beta^{-1}=(1-\rho)\hat\bSig+\rho\sigma^2\bC_\beta,
\end{equation}
where $\theta=(\sigma^2,\beta,\rho)$. Inspection of \eqref{eq:additive_shape} reveals that ${\bK}_{\theta,{\rm a}}$ shrinks the residuals' sample covariance $\hat\bSig$ toward the graph prior $\sigma^2\bC_\beta$. The rate $\beta$ and graph Laplacian $\bL$ shape the prior's structure via the diffusion kernel parameterization.

We call an estimator \emph{equivariant} under $\bG_
\beta$ if the operations of filtering the data and forming the estimator commute. The sample mean and covariance are equivariant because $\bar{\boldsymbol{e}}=\bG_\beta\bar{\bvareps}$ and
$\hat{\bSig}_{\cG}=\bG_\beta\hat\bSig\bG_\beta$, but we require at least $N$
residuals or regularization for $\hat\bSig_{\cG}$ to be invertible.
Next, we examine the role of the graph filter $\bG_\beta$ in the absence of regularization.
\begin{proposition}[Score invariance]\label{prop:invariance}
Consider an invertible graph filter $\bG_\beta$ and equivariant sample estimates formed with $C\geq N$ residuals. Then the non-conformity scores of the filtered and unfiltered residuals coincide, i.e., $(\be(\by)-\bar{\be})^\top\hat{\bSig}_{\cG}^{-1}(\be(\by)-\bar{\be}) = (\bvareps(\by)-\bar{\bvareps})^\top\hat{\bSig}^{-1}(\bvareps(\by)-\bar{\bvareps})$ for
every $\by$. Thus, graph filtering leaves the prediction region unchanged.
\end{proposition}
\begin{proof} We have
$\boldsymbol{e}-\bar{\boldsymbol{e}}=\bG_\beta(\bvareps-\bar{\bvareps})$ and
$\bG_\beta\hat\bSig_{\cG}^{-1}\bG_\beta=\hat\bSig^{-1}$, so the claimed equality of the non-conformity scores follows.
\end{proof}
Proposition \ref{prop:invariance} exposes that graph filtering residuals is only useful when
there are fewer residuals than nodes. Regularization is unavoidable in such a data-limited regime, and the covariance estimators are no longer equivariant. Crucially, the non-conformity scores and the resulting ellipsoidal prediction region \emph{will depend} on $\bG_\beta$ through the prior $\sigma^2\bC_\beta$ in~\eqref{eq:additive_shape}. Since the graph offers guidance on where the residual dependencies reside (cf.~Fig.~\ref{fig:motivation}), we henceforth use $\cG$ exclusively to select which empirical dependencies are retained by the score.

\subsection{Multiplicative Graph Perturbations}\label{subsec:multiplicative}

Let us again recall the discussion in Section~\ref{ssec:reg_cov_prelim} with $\bv=\mathbf{0}$ and a multiplicative perturbation 
\begin{equation}\label{eq:mult_model}
\bu=\sqrt{1-\rho}\,\mathbf{1}+\sqrt{\rho}\,\bD_\beta^{-1/2}\bG_\beta\bnu
\end{equation}
that combines a
constant gain with zero-mean white noise $\bnu$ diffused on the graph, where $\beta\geq0$ and $\rho\in[0,1]$. Then
$\mathbb{E}[\bu\bu^\top]=\bT :=(1-\rho)\bJ+\rho\bC_\beta$ 
and~\eqref{eqn:perturbed} becomes
\begin{equation}\label{eq:multiplicative_shape}
{\bK}_{\theta,{\rm m}}=\bT \circ\hat\bSig=(1-\rho)\hat\bSig+\rho\,\bC_\beta\circ\hat\bSig.
\end{equation}
The multiplicative shape matrix $\bK_{\theta,{\rm m}}$ retains the empirical variance of every node (cf. the unit diagonal entries of $\bC_\beta$) and minimally distorts the empirical dependence between nearby nodes. It does attenuate the dependence between distant nodes,
which cannot be reliably estimated from few residuals anyways. In contrast, the additive shape matrix $\bK_{\theta,\rm a}$ in \eqref{eq:additive_shape}
replaces part of the empirical nodal variances and cross-node dependencies by those of the prior $\sigma^2\bC_{\beta}$, leading to predictive region reductions only when the residuals actually follow this prior. Both proposed shapes ensure that the non-conformity score~\eqref{eq:graph_score} is well defined even when we have fewer residuals than nodes and leave coverage unaffected as we will see later. All in all, they only differ in the $\Vol(\cC_t(\alpha))$ they induce. Henceforth, we refer to the regions shaped by $\bK_{\theta,\rm a}$ and $\bK_{\theta, \rm m}$ as \texttt{GraphAdd} and \texttt{GraphMult}, for graph-aware additive and multiplicative regularized regions, respectively.


\section{Sliding-Window Graph-Aware Ellipsoids}\label{sec:window}
In the sliding-window regime, the ellipsoidal prediction region at time $t$ is constructed only from the $w$ most recent residuals. This enables tracking changes in the residual distribution. As in split
CP (Section \ref{ssec:cp_prelim}), we separate the residuals used to construct
the score from those used to calibrate it. In particular, the window is split into an estimation block $\cW_t^{\rm e}=\{t-2g-w+2,\ldots,t-2g-w_c+1\}$ of $w_e=w-w_c$ residuals  that precedes a calibration block $\cW_t^{\rm c}=\{t-g-w_c+1,\ldots,t-g\}$ of length $w_c$. A lag $g\geq1$ separates the end of the estimation block from the start of the calibration block and the end of the calibration block
from the current time, with $g=1$ yielding adjacent blocks; see also Fig. \ref{fig:sliding_window}. 
The residuals in $\cW_t^{\rm e}$ inform the shape of the graph-aware ellipsoid, while the calibration block determines its radius (hence, the coverage).

In the sequel, $\bK_\theta(\hat\bSig)$ generically denotes ${\bK}_{\theta,\rm a}$ in~\eqref{eq:additive_shape} or ${\bK}_{\theta,\rm m}$
in~\eqref{eq:multiplicative_shape}. These are computed from a sample covariance $\hat\bSig$; the choice of $\theta=(\sigma^2, \beta,\rho)$ is discussed in Section~\ref{sec:experiments}. 

\subsection{Ellipsoidal Prediction Region}\label{ssec:window_region}

At time $t$, before $\by_t$ is revealed, the sample mean $\bar{\bvareps}_t$, the sample covariance
$\hat\bSig_t$, and the shape $\bK_t=\bK_\theta(\hat\bSig_t)$ are computed from the residuals in the
estimation block $\cW_t^{\rm e}$. Given those, $w_c$ non-conformity scores are subsequently evaluated via
\begin{equation*}
s_i=(\bvareps_i-\bar{\bvareps}_t)^\top\bK_t^{-1}(\bvareps_i-\bar{\bvareps}_t),\qquad
i\in\cW_t^{\rm c}.
\end{equation*}
The $\lceil(1-\alpha_t)(w_c+1)\rceil$-th smallest value among $\{s_i\}_{i\in\cW_t^{\rm c}}$ is set as the radius $q_t$ of the prediction region
\begin{equation}\label{eq:windowregion}
\cC_t(\alpha_t)=\hat\by_t+\cB\big(q_t,\bar{\bvareps}_t,\bK_t\big),
\end{equation}
where $\alpha_t=\alpha$ or, to accommodate drift, $\alpha_t$ is updated via ACI~\cite{gibbs2021aci}.
Since $\bar{\bvareps}_t$ and $\bK_t$ depend only on $\cW_t^{\rm e}$, the calibration and test
residuals are scored with the same fixed function.

Once $\by_t$ is revealed, we: (i) form the residual
$\bvareps_t$; (ii) evaluate the binary miscoverage indicator $\err_t=\ind\{\by_t\notin\cC_t(\alpha_t)\}$; and (iii) obtain $\alpha_{t+1}$ via the ACI update 
\begin{equation}\label{eq:alpha_t_update}
\alpha_{t+1}=\alpha_t+\gamma(\alpha-\err_t).
\end{equation}
The window then slides by one step.
The oldest residual is dropped from the estimation block, the oldest calibration residual is included in the estimation block, and $\bvareps_t$ is added to $\cW_{t+1}^{\rm c}$. The region at time $t+1$ is
recomputed from the updated blocks. The procedure is summarized in Algorithm~\ref{alg:window} (where $g=1$ from simplicity) and Fig.~\ref{fig:sliding_window}.

\begin{algorithm}[t]
\caption{Sliding-window graph-aware ellipsoids}\label{alg:window}
\begin{algorithmic}[1]
\Require Graph $\cG$, $w_e$, $w_c$, $\alpha$, $\theta=(\sigma^2,\beta,\rho)$, ACI step $\gamma\geq0$, initial residuals $\{\bvareps_i\}_{i<t_0}$
\State $\alpha_{t_0}\gets\alpha$
\For{$t=t_0,t_0+1,\ldots$}
\State {\small $\cW_t^{\rm e}\gets\{t-w,\ldots,t-w_c-1\}$, $\cW_t^{\rm c}\gets\{t-w_c,\ldots,t-1\}$}
\State Compute $\bar{\bvareps}_t$, $\hat\bSig_t$ from $\cW_t^{\rm e}$ and
$\bK_t\gets\bK_\theta(\hat\bSig_t)$
\State $s_i\gets(\bvareps_i-\bar{\bvareps}_t)^\top\bK_t^{-1}(\bvareps_i-\bar{\bvareps}_t)$,
$i\in\cW_t^{\rm c}$
\State $q_t\gets\lceil(1-\alpha_t)(w_c+1)\rceil$-th smallest of $\{s_i\}$
\State Output $\cC_t(\alpha_t)=\hat\by_t+\cB(q_t,\bar{\bvareps}_t,\bK_t)$
\State Observe $\by_t$; $\bvareps_t\gets\by_t-\hat\by_t$; $\err_t\gets\ind\{\by_t\notin\cC_t(\alpha_t)\}$
\State $\alpha_{t+1}\gets\alpha_t+\gamma(\alpha-\err_t)$
\EndFor
\end{algorithmic}
\end{algorithm}

\subsection{Theoretical Guarantees}\label{ssec:window_coverage}

Here, we provide two types of coverage guarantees in the sliding-window setting. For a fixed level $\alpha_t\equiv\alpha$ and under mild assumptions, we bound the marginal coverage $\Prob(\by_t\in\cC_t(\alpha))$ at a given time $t$. When ACI is enabled to track distributional shifts, we bound the long-run miscoverage rate $\frac{1}{T}\sum_{t=1}^T\err_t$ in \eqref{eq:online_coverage} for an arbitrary residual sequence.
\vspace{2pt}

\noindent\textbf{Marginal coverage.} Let $\cF_t^{\rm e}\subseteq\cF_{t-1}$ denote the information contained in the residuals up to the
end of the estimation block. Then $\bar{\bvareps}_t$ and $\bK_t$ are determined by
$\cF_t^{\rm e}$ only, i.e., without the calibration and test residuals. So the
calibration and test scores are all computed with the same $\bar{\bvareps}_t$ and $\bK_t$.

Assume that the residuals are $m$-dependent, i.e., $\{\bvareps_i\}_{i\leq k}$ is independent
of $\{\bvareps_i\}_{i\geq k+m+1}$ for every $k$. This holds when $g\geq m+1$, so the estimation block ends at least $m+1$ steps before $\cW_t^{\rm c}$ begins. For $m=0$, i.e., independent residuals, no gap is
needed. Let $F_t$ be the CDF of the test score $s_t$ given $\cF_t^{\rm e}$ and when the calibration
residuals are identically distributed, let $F_{\rm c}$ be the CDF of their scores given
$\cF_t^{\rm e}$. Also, let $\bSig=\bD_\Sigma^{1/2}\bR\bD_\Sigma^{1/2}$ be the true covariance of the residuals in
the estimation block, where $\bD_\Sigma=\diag(\bSig)$ and $\bR$ is the unit-diagonal normalized covariance matrix. Lastly, let
$v_{ab}=\mathrm{Var}(z_az_b)$ for the standardized residual $\bz=\bD_\Sigma^{-1/2}(\bvareps-\E[\bvareps])$. We state our first coverage result; see Appendix \ref{ssec:app_A} for a proof.

\begin{theorem}[Coverage and shape error]\label{thm:window}
Suppose that the residuals are $m$-dependent and that the blocks are separated as above ($g\geq m+1$).
\begin{description}
\item[(a) Coverage loss.]  If the calibration residuals are identically distributed, then
\begin{multline}\label{eq:dependent}
\Prob(\by_t\in\cC_t(\alpha))\geq1-\alpha\\
-\E\big[\dtv(F_{\rm c},F_t)\big]-\sqrt{\frac{\pi(m+1)}{2w_c}}.
\end{multline}
\item[(b) Exact coverage~\cite{angelopoulos2023gentle}.]  If $m=0$ and the calibration and test residuals are identically
distributed, then $\Prob(\by_t\in\cC_t(\alpha))\geq1-\alpha$. Further, 
$\Prob(\by_t\in\cC_t(\alpha))\leq1-\alpha+\frac{1}{w_c+1}$ if the scores are almost surely
distinct.
\item[(c) Graph-aware shape error.] Suppose the residuals in the estimation block are
identically distributed with known mean. Then, for $\bK_\theta=\bT_\theta\circ\hat\bSig+\bP_\theta$
with deterministic $\bT_\theta$ and $\bP_\theta$ [cf. \eqref{eq:additive_shape} and \eqref{eq:multiplicative_shape}], we have
\begin{align}
&\E\left[\big\|\bD_\Sigma^{-1/2}(\bK_\theta-\bSig)\bD_\Sigma^{-1/2}\big\|_F^2\right]\nonumber\\
&\leq\big\|(\bT_\theta-\bJ)\circ\bR+\bD_\Sigma^{-1/2}\bP_\theta\bD_\Sigma^{-1/2}\big\|_F^2\nonumber\\
&\quad+\frac{2m+1}{w_e}\sum_{a,b}[\bT_\theta]_{ab}^2\,v_{ab},\label{eq:shape_error}
\end{align}
with equality for $m=0$.
\end{description}
\end{theorem}

Theorem~\ref{thm:window} asserts that the sliding-window ellipsoidal prediction region is valid under the $m$-dependence assumption on the residuals, and that its efficiency is governed by the error of the shape. Specifically, (a) bounds the coverage loss by the extent to which the
CDF of the test score $s_t$ differs from that of the calibration scores $s_i$, and a term that accounts for the
finite length of the calibration block and the temporal dependence among its residuals. When there is no
dependence or drift, (b) restates the classical guarantee of split CP~\cite{angelopoulos2023gentle} with coverage bounded from below and above by $1-\alpha$ and $1-\alpha+1/(w_c+1)$, respectively. Claim~(c) elucidates how $\cG$ affects the shape, and thereby the volume of the prediction region. The first term in~\eqref{eq:shape_error} is a bias, which depends on the graph through
$\bC_\beta$. For $\bK_{\theta, \rm a}$, it vanishes when the prior $\sigma^2\bC_\beta$ equals the covariance $\bSig$ of
the residuals. Likewise for $\bK_{\theta, \rm m}$, when $\bT_\theta$ retains every nonzero residual correlation, i.e.,
$[\bC_\beta]_{ab}=1$ if $R_{ab}\neq0$. The second term is a variance, which scales as
$(2m+1)\|\bT_\theta\|_F^2/w_e$. Recall $\|\bT_\theta\|_F^2=(1-\rho)^2N^2$ for $\bK_{\theta, \rm a}$. For $\bK_{\theta, \rm m}$,
$\|\bT_\theta\|_F^2=(1-\rho)^2N^2+2\rho(1-\rho)\mathbf{1}^\top\bC_\beta\mathbf{1}+\rho^2\|\bC_\beta\|_F^2$,
and the last two terms grow with $N$ times the size of the graph neighborhoods rather than
with $N^2$. Hence, $\bK_{\theta, \rm a}$ reduces the variance only by a factor $(1-\rho)^2$, while $\bK_{\theta, \rm m}$ shaves off
the $N^2$ scaling as $\rho\to1$. Since a larger shape error must be compensated by a larger radius,
\texttt{GraphMult} yields smaller regions from short estimation blocks, even when $N\gg w_e$.\vspace{2pt}

\noindent\textbf{Long-run coverage.} With ACI, the long-run guarantee of~\cite{gibbs2021aci} applies
directly, since it holds for any score function. Set $q_t=+\infty$ if
$\lceil(1-\alpha_t)(w_c+1)\rceil>w_c$ and $\cC_t(\alpha_t)=\emptyset$ if
$\lceil(1-\alpha_t)(w_c+1)\rceil\leq0$. Then, for $\alpha_1\in[0,1]$ and $\gamma>0$, we have
\begin{equation}\label{eq:aci_longrun}
\left|\frac{1}{T}\sum_{t=1}^{T}\err_t-\alpha\right|\leq\frac{\max\{\alpha_1,1-\alpha_1\}+\gamma}{\gamma T}
\end{equation}
for every $T\geq1$ and every residual sequence. Unlike Theorem~\ref{thm:window}, this guarantee controls the frequency of errors over time and says nothing about the coverage at a given time.
\begin{figure*}[t]
\centering
\providecommand{\bvareps}{\bm{\varepsilon}}
\providecommand{\bK}{\mathbf{K}}
\providecommand{\bSig}{\bm{\Sigma}}
\providecommand{\by}{\mathbf{y}}
\providecommand{\bc}{\mathbf{c}}
\providecommand{\bI}{\mathbf{I}}
\providecommand{\bdelta}{\bm{\delta}}
\providecommand{\cB}{\mathcal{B}}
\providecommand{\cC}{\mathcal{C}}
\providecommand{\cW}{\mathcal{W}}
\providecommand{\err}{\mathrm{err}}
\providecommand{\ind}{\mathbf{1}}
\definecolor{cEst}{RGB}{66,114,196}   
\definecolor{cCal}{RGB}{237,125,49}   
\definecolor{cTst}{RGB}{200,60,60}    
\tikzset{
  every node/.style={font=\footnotesize},
  box/.style={draw=#1!80!black, fill=#1!20, rounded corners=2pt, line width=0.5pt,
              inner sep=2.5pt, align=center},
  link/.style={-latex, line width=0.5pt, draw=black!70},
  lbl/.style={font=\scriptsize},
  cellE/.style={draw=black!60, fill=cEst!20},
  cellC/.style={draw=black!60, fill=cCal!20},
  cellT/.style={draw=black!60, fill=cTst!20},
  cellU/.style={draw=black!60, pattern=north east lines, pattern color=black!40},
  cellD/.style={draw=black!35, dashed},
  brc/.style={decorate, decoration={brace, amplitude=3pt}, line width=0.5pt},
}
\begin{tikzpicture}[x=0.78cm, y=1cm]
\def\h{0.34}
\def\nuv{0.25}
\node[anchor=east] at (-0.1,\h/2) {$t$};
\foreach \k in {0,...,10} {
  \pgfmathsetmacro{\op}{0.06+0.6*(1-\nuv)^(10-\k)}
  \fill[cEst, fill opacity=\op] (\k,0) rectangle ++(1,\h);
  \draw[black!60] (\k,0) rectangle ++(1,\h);}
\draw[cellT] (11,0) rectangle ++(1,\h);
\draw[brc] (11,-0.05) -- (0,-0.05) node[midway, below=1.5pt, lbl]
  {weights $\omega_{t-1,i}$, decaying as $(1-\nu)^{t-1-i}$};
\begin{scope}[yshift=-0.95cm]
\node[anchor=east] at (-0.1,\h/2) {$t+1$};
\foreach \k in {0,...,11} {
  \pgfmathsetmacro{\op}{0.06+0.6*(1-\nuv)^(11-\k)}
  \fill[cEst, fill opacity=\op] (\k,0) rectangle ++(1,\h);
  \draw[black!60] (\k,0) rectangle ++(1,\h);}
\draw[cellT] (12,0) rectangle ++(1,\h);
\end{scope}
\draw[link, dashed] (11.5,0) -- (11.5,-0.95+\h);
\node[box=cEst, text width=3.9cm, minimum height=1.32cm, anchor=south] (S) at (3,0.78) {%
  \textbf{Shape from past residuals}\\[1pt]
  $\bc_{t-1},\hat\bSig_{t-1}$: weighted moments\\
  $\bK_{t-1}=\bK_\theta(\hat\bSig_{t-1})+\lambda\bI$};
\node[box=cCal, text width=3.7cm, minimum height=1.32cm, anchor=south] (Q) at (8.3,0.78) {%
  \textbf{Threshold from past errors}\\[1pt]
  $q_t=q_1+\sum_{i<t}\gamma_i(\err_i-\alpha)$};
\node[box=cTst, text width=4.6cm, minimum height=1.32cm, anchor=south west] (T) at (11.3,0.78) {%
  \textbf{Region and error at $t$}\\[1pt]
  $\cC_t=\hat\by_t+\cB\big(N(e^{q_t}-1),\bc_{t-1},\bK_{t-1}\big)$\\
  $s_t=(\bvareps_t-\bc_{t-1})^\top\bK_{t-1}^{-1}(\bvareps_t-\bc_{t-1})$\\
  $\err_t=\ind\{\log(1+s_t/N)>q_t\}$};
\draw[link] (S.north) |- node[pos=0.75, above, lbl] {$\bc_{t-1},\bK_{t-1}$}
  ($(T.north west)+(0.5,0.2)$) -- ($(T.north west)+(0.5,0)$);
\draw[link] (Q.east |- T.west) -- node[above, lbl] {$q_t$} (T.west);
\draw[link] (3,\h+0.05) -- (S.south -| 3,0);
\draw[link] (8.3,\h+0.05) -- (Q.south -| 8.3,0);
\draw[link, latex-] (11.5,\h) -- (T.south -| 11.5,0);
\node[box=cEst, text width=4.5cm, anchor=north west] (U) at (14.6,\h+0.1) {%
  \textbf{Update with} $\bdelta_t=\bvareps_t-\bc_{t-1}$\\[1pt]
  $\bc_t=\bc_{t-1}+\nu_t\bdelta_t$\\
  $\hat\bSig_t=(1-\nu_t)\hat\bSig_{t-1}+\nu_t(1-\nu_t)\bdelta_t\bdelta_t^\top$\\
  $q_{t+1}=q_t+\gamma_t(\err_t-\alpha)$};
\draw[link] (12,\h/2) -- node[above, lbl] {$\bvareps_t,\err_t$} (U.west |- 0,\h/2);
\draw[link] (U.west |- 0,-0.95+\h/2) -- node[below, lbl] {$\bc_t,\bK_t,q_{t+1}$} (13,-0.95+\h/2);
\end{tikzpicture}
\caption{Online graph-aware ellipsoids (Algorithm~\ref{alg:online}). At time $t$, all past residuals determine the center $\bc_{t-1}$ and the shape $\bK_{t-1}$ through the forgetting weights
$\omega_{t-1,i}$ (indicated by the shade of each residual), and all past errors determine the threshold $q_t$. The region $\cC_t$ is then evaluated on the current residual. The residual
$\bvareps_t$ and the error $\err_t$ update the center, the shape, and the threshold, and
$\bvareps_t$ joins the past residuals at time $t+1$.}
\label{fig:pipeline}
\end{figure*}
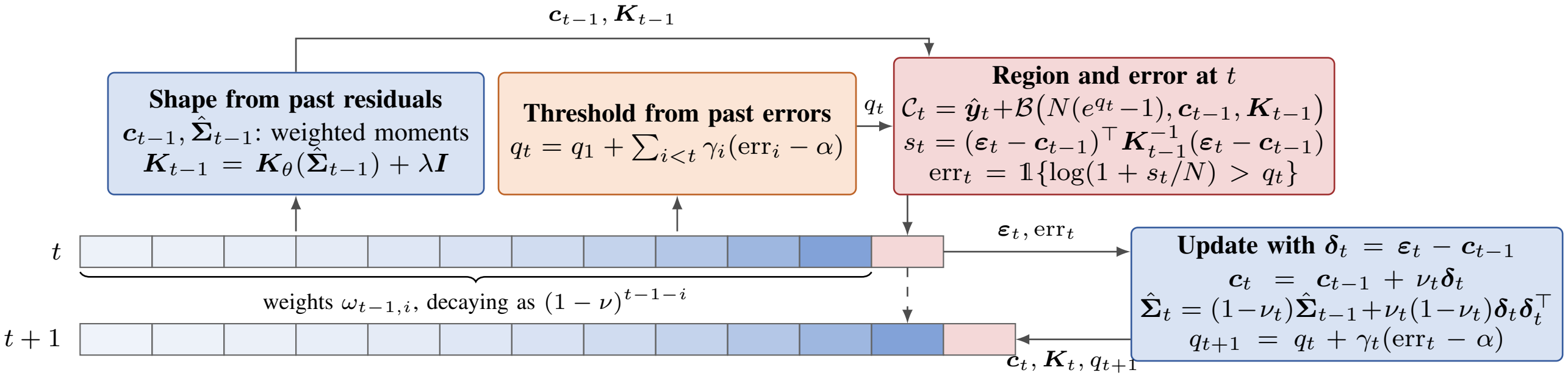


\section{Online Graph-Aware Ellipsoids}\label{sec:online}

The sliding-window scheme requires $\mathcal{O}(wN + N^2)$ memory to store the length-$w$ residual window and shape-related matrices. At each time step, Algorithm~\ref{alg:window} recomputes the shape and sorts the calibration non-conformity scores to determine the quantile threshold. Thus, it cannot return a region until the first $w$ residuals have been batched. It also sets aside the calibration residuals when estimating the shape, arguably a form of inefficiency and added delay. In contrast, in the online regime data arrive in a streaming fashion, and ellipsoidal regions must be produced at every $t=1,2,\ldots$, with $\mathcal{O}(N^2)$ memory and without storing past residuals. To this end, here we devise recursive shape updates by bringing to bear online covariance estimators together with quantile trackers in the spirit of online CP~\cite{gibbs2021aci,angelopoulos2024decaying}. The novel online procedure offers quantifiable performance in the form of a long-run coverage guarantee that holds for arbitrary residual sequences.
\subsection{Tracking Ellipsoidal Prediction Regions}

We devise an online CP procedure for time series over graphs. The method recursively updates the shape and quantile threshold as new residuals become available; see Fig.~\ref{fig:pipeline}.\vspace{2pt}

\noindent\textbf{Recursive shape estimation.} We maintain running estimates of the center $\bc_t$ and covariance $\hat\bSig_t$, initialized as $\bc_0=\mathbf{0}$ and $\hat\bSig_0=\mathbf{0}$.
Upon observing the residual $\bvareps_t$, these are updated as
\begin{align}
\bc_t&=\bc_{t-1}+\nu_t\bm{\delta}_t,\label{eq:online_center}\\
\hat\bSig_t&=(1-\nu_t)\hat\bSig_{t-1}+\nu_t(1-\nu_t)\bm{\delta}_t\bm{\delta}_t^\top,
\label{eq:online_cov}
\end{align}
where $\bm{\delta}_t:=\bvareps_t-\bc_{t-1}$. Here $\nu\in(0,1]$ is a fixed innovation weight, $1-\nu$ is the forgetting factor, and
$\nu_t:=\max\{1/t,\nu\}$. With $\omega_{t,i}=\nu_i\prod_{j=i+1}^{t}(1-\nu_j)$, which are
nonnegative and sum to one, recursions~\eqref{eq:online_center}--\eqref{eq:online_cov} yield the weighted
moments
\begin{equation}\label{eq:weighted_moments}
\bc_t=\sum_{i=1}^{t}\omega_{t,i}\bvareps_i,\qquad
\hat\bSig_t=\sum_{i=1}^{t}\omega_{t,i}(\bvareps_i-\bc_t)(\bvareps_i-\bc_t)^\top .
\end{equation}
Choosing $t\leq\lfloor1/\nu\rfloor$ and $\omega_{t,i}=1/t$, yields the sample
mean $\bc_t$ and covariance $\hat\bSig_t$ as in Welford's recursion~\cite{welford1962note}. For
$\omega_{t,i}=\nu(1-\nu)^{t-i}$, $i>\lfloor1/\nu\rfloor$, the weights decay geometrically with the residual lag, shrinking by a factor of $e$ every $1/\nu$ steps.

Again, $\hat\bSig_t$ is used to compute a graph-aware shape which defines the ellipsoidal prediction region at time $t+1$, as
\begin{equation}\label{eq:online_shape}
\bK_t=\bK_\theta(\hat\bSig_t)+\lambda\bI,
\end{equation}
where $\lambda>0$ ensures invertibility of 
$\bK_\theta$ since $\hat\bSig_0=\mathbf{0}$.\vspace{2pt}

\noindent\textbf{Online threshold calibration.} At time $t$, the region is defined through the non-conformity score
of the current residual with respect to the center $\bc_{t-1}$ and the shape $\bK_{t-1}$ available
before $\by_t$ is revealed, namely
\begin{equation*}
s_t(\by)=(\bvareps_t(\by)-\bc_{t-1})^\top\bK_{t-1}^{-1}(\bvareps_t(\by)-\bc_{t-1}).
\end{equation*}
Since there is no calibration block in the online setting, the radius of the region is tracked over time instead of
being computed as an empirical quantile. The non-conformity scores grow with $N$ and with the conditioning of
$\bK_{t-1}$, which changes as the shape is updated. This motivates tracking a threshold $q_t$ based on the
transformed non-conformity score
\begin{equation}\label{eq:logscore}
\varphi(s)=\log(1+s/N).
\end{equation}
Because $\varphi$ is increasing, thresholding $\varphi(s_t)$ is equivalent to thresholding $s_t$,
while the range of $\varphi(s_t)$ grows only logarithmically with the shape's condition number.
All in all, the prediction region at time $t$ is
therefore given by
\begin{equation}
\begin{aligned}
    \cC_t&=\{\by:\varphi(s_t(\by))\leq q_t\} \notag\\
&=\hat\by_t+\cB\big(N(e^{q_t}-1),\bc_{t-1},\bK_{t-1}\big). \label{eq:online_region}
\end{aligned}
\end{equation}
Apparently, $\cC_t$ depends only on past
residuals and the current prediction $\hat\by_t$, and $\bvareps_t$ does not inform its own region. 

Once $\by_t$ is revealed, the residual $\bvareps_t$ determines the error
$\err_t=\ind\{\varphi(s_t(\by_t))>q_t\}$, and the threshold is updated by an online subgradient step on the pinball loss~\cite{angelopoulos2024decaying}
\begin{equation}\label{eq:online_threshold}
q_{t+1}=q_t+\gamma_t(\err_t-\alpha),
\end{equation}
where $\gamma_t>0$ a is step size. 
The overall online procedure is summarized in Algorithm~\ref{alg:online} and Fig.~\ref{fig:pipeline}.

\begin{algorithm}[t]
\caption{Online graph-aware ellipsoids}\label{alg:online}
\begin{algorithmic}[1]
\Require Graph $\cG$, $\alpha$, $\theta=(\sigma^2,\beta,\rho)$, innovation weight $\nu\in(0,1]$, step sizes
$\{\gamma_t\}$, initial threshold $q_1$, ridge $\lambda > 0$
\State $\bc_0\gets\mathbf{0}$, $\hat\bSig_0\gets\mathbf{0}$,
$\bK_0\gets\bK_\theta(\hat\bSig_0)+\lambda\bI$
\For{$t=1,2,\ldots$}
\State Output $\cC_t=\hat\by_t+\cB\big(N(e^{q_t}-1),\bc_{t-1},\bK_{t-1}\big)$
\State Observe $\by_t$; $\bvareps_t\gets\by_t-\hat\by_t$
\State $s_t\gets(\bvareps_t-\bc_{t-1})^\top\bK_{t-1}^{-1}(\bvareps_t-\bc_{t-1})$
\State $\err_t\gets\ind\{\varphi(s_t)>q_t\}$
\State $q_{t+1}\gets q_t+\gamma_t(\err_t-\alpha)$
\State $\nu_t\gets\max\{1/t,\nu\}$; $\bm{\delta}_t\gets\bvareps_t-\bc_{t-1}$
\State $\bc_t\gets\bc_{t-1}+\nu_t\bm{\delta}_t$
\State $\hat\bSig_t\gets(1-\nu_t)\hat\bSig_{t-1}+\nu_t(1-\nu_t)\bm{\delta}_t\bm{\delta}_t^\top$
\State $\bK_t\gets\bK_\theta(\hat\bSig_t)+\lambda\bI$
\EndFor
\end{algorithmic}
\end{algorithm}

\subsection{Theoretical Guarantees}\label{ssec:online_coverage}

We derive a long-run coverage guarantee and a bound on the shape error. The graph enters the former only through $\lambda_{\min}(\bK_t)$, which determines the constant in the deviation of the long-run miscoverage rate from $\alpha$. The shape error affects the volume via the graph-dependent perturbations $\bT_\theta$ and $\bP_\theta$.

To bound the shape error, we consider residuals with a constant mean $\bmu$ and time-varying
covariances $\bSig_i=\E[(\bvareps_i-\bmu)(\bvareps_i-\bmu)^\top]$. Let the current covariance 
be $\bSig_t$ and $\bR_t = \bD_t^{-1/2}\bSig_t\bD_t^{-1/2}$ be its unit-diagonal normalized version, where $\bD_t=\diag(\bSig_t)$. 
Also let $\bz_i=\bD_t^{-1/2}(\bvareps_i-\bmu)$, $i\leq t$, be the past residuals centered and standardized by
the current variances. We do not assume independence over time, but require the temporal
correlations to be summable. Specifically, for some $\kappa\geq1$ and all $i\leq t$ and nodes $a,b$,
\begin{equation}\label{eq:summable}
\sum_{j=1}^t\big|\mathrm{Corr}(x_i,x_j)\big|\leq\kappa,
\end{equation}
both for $x_i=[\bz_i]_a[\bz_i]_b$ and for $x_i=[\bz_i]_a$. 
The guarantees of Algorithm~\ref{alg:online} are stated next; the proofs are in Appendix \ref{ssec:app_B}.
\begin{theorem}[Long-run coverage and shape error]\label{thm:online}
\mbox{}
\begin{enumerate}
\item[(a)] \textbf{Long-run coverage~\cite{angelopoulos2024decaying}.} Suppose that $\|\bvareps_t\|_2\leq B$ and
$\lambda_{\min}(\bK_t)\geq\pi_{\min}>0$ for all $t$. Then the log-scores satisfy
$0\leq\varphi(s_t)\leq\bar\varphi$ with $\bar\varphi=\varphi(4B^2/\pi_{\min})$. If, in addition,
$q_1\in[0,\bar\varphi]$ and $\{\gamma_t\}$ is positive and nonincreasing, then, for every $T\geq1$
and every residual sequence, we have
\begin{equation}\label{eq:longrunbound}
\left|\frac{1}{T}\sum_{t=1}^{T}\err_t-\alpha\right|\leq\frac{2(\bar\varphi+\gamma_1)}{T\gamma_T}.
\end{equation}
\item[(b)] \textbf{Graph-aware shape error.} Suppose that the residuals have zero mean and satisfy~\eqref{eq:summable},
that $\mathrm{Var}([\bz_i]_a[\bz_i]_b)\leq v_{ab}$ and
$\|\bD_t^{-1/2}(\bSig_{i+1}-\bSig_i)\bD_t^{-1/2}\|_F\leq\delta$ for all $i<t$, and that $\bT_\theta$,
with entries in $[0,1]$ and $\bP_\theta$ are deterministic. Then the graph-aware shape~\eqref{eq:online_shape}
satisfies
\begin{align}
&\E\left[\big\|\bD_t^{-1/2}(\bK_t-\bSig_t)\bD_t^{-1/2}\big\|_F\right]\nonumber\\
&\leq\big\|(\bT_\theta-\bJ)\circ\bR_t+\bD_t^{-1/2}(\bP_\theta+\lambda\bI)\bD_t^{-1/2}\big\|_F\nonumber\\
&+\sqrt{\kappa\|\bomega_t\|_2^2\sum_{a,b}[\bT_\theta]_{ab}^2\,v_{ab}}
+\delta\,\ell_t+\kappa N\tau_t\|\bomega_t\|_2^2,\label{eq:tracking}
\end{align}
where $\|\bomega_t\|_2^2=\sum_{i=1}^t\omega_{t,i}^2$, $\ell_t=\sum_{i=1}^t\omega_{t,i}(t-i)$, and
$\tau_t=\max_{i\leq t}\tr(\bD_t^{-1}\bSig_i)/N$.
\end{enumerate}
\end{theorem}

Claim (a) asserts that the long-run miscoverage rate converges to $\alpha$ for every residual
sequence. Specifically, with step size $\gamma_t=\gamma_1t^{-\zeta}$,
$\zeta\in[0,1)$, the rate is $\mathcal{O}(T^{\zeta-1})$. The graph-aware shape enters only through $\pi_{\min}$,
which bounds the log-scores and hence the range $[0,\bar\varphi]$ over which the threshold must adapt. Although (a) restates the guarantee from~\cite{angelopoulos2024decaying}, we specialize it to the graph setting dealt with here as follows.

\begin{corollary}[Graph-induced eigenvalue floor]\label{cor:invertible}
Let $c=e^{-\beta\lambda_{\max}(\bL)}$. For every $t$, we have
\begin{equation*}
\lambda_{\min}(\bK_{\theta, \rm a})
\geq\lambda+\rho c\,\sigma^2\, \text{ and } \,
\lambda_{\min}(\bK_{\theta, \rm m})
\geq\lambda+\rho c\min_u[\hat\bSig_t]_{uu}.
\end{equation*}
Hence, for $\bK_{\theta, \rm a}$, \eqref{eq:longrunbound} holds with $\pi_{\min}=\lambda+\rho c\,\sigma^2$, so that
\begin{equation}\label{eq:phibar_graph}
\bar\varphi=\log\Big(1+\frac{4B^2}{N(\lambda+\rho c \sigma^2)}\Big),
\end{equation}
and the same holds for $\bK_{\theta, \rm m}$ with $\sigma^2$ replaced by a lower bound on
$[\hat\bSig_t]_{uu}$ over all $u$ and $t$.
\end{corollary}
Without the graph prior, $\rho=0$ and \eqref{eq:phibar_graph} requires $\lambda>0$. The ridge trades a larger $\bar\varphi$ (of order $\log(1/\lambda)$) against the bias $\lambda\bD_t^{-1}$ in (b). 
The graph prior removes this trade-off at the price of increasing $\bar\varphi$ by at most 
$\lambda_{\max}(\bL)\beta\leq2\beta$.

Claim (b) extends Claim (c) in Theorem~1 to a drifting covariance. The first two terms in \eqref{eq:tracking} are the (time $t$) bias and standard deviation. The third summand is the lag caused by the drift, 
with $\ell_t$ being the average age of the residuals.
The last term is the cost of estimating the center, where $\tau_t=1$ in the absence of drift. As $t\to\infty$, $\|\bomega_t\|_2^2\to\nu/(2-\nu)$ and
$\ell_t\to(1-\nu)/\nu$. Hence, decreasing $\nu$ reduces the variance but increases the lag. As in
Theorem~1, $\bT_\theta$ reduces the variance by downscaling pairs of distant nodes. The lag does not depend on $\bT_\theta$. For the same variance, the graph prior thus admits a larger $\nu$ than the sample covariance, $\bT_\theta=\bJ$, and hence tracks a drifting covariance faster (i.e., with a smaller lag).

\renewcommand{\thefootnote}{$\dagger$}
\section{Numerical Experiments}\label{sec:experiments}

Our comprehensive evaluation protocol comprises experiments\footnotemark{} on synthetic and real-world time series over graphs. 
{\footnotetext{\scriptsize Code repository: \url{https://github.com/sonakshi2308/CP_timeseries_graphs}}}

\noindent\textbf{Baselines.}
For the \emph{sliding-window} setting, we consider the following three baselines. (i) The naive method
\texttt{Box}~\cite{DIQUIGIOVANNI2022104879} uses the maximum of the node-wise absolute residuals as the score, thus yielding a box-shaped region. (ii) \texttt{MultiDimSPCI}~\cite{xu2024multidimspci} constructs ellipsoidal regions with a fixed
shape estimated once from training residuals and a radius from sequentially estimated score
quantiles. As training residuals are unavailable in our setting, we estimate its covariance
from an initial block of residuals with the ridge $0.01\bar{v}\bI$, where $\bar{v}$ is the
average residual variance, and replace its quantile-random-forest threshold, which
under-covered and gave unbounded regions on our data, with the ACI-calibrated quantile used by the other methods. (iii) \texttt{SampleCov-W}, in contrast to (ii), re-estimates the sample covariance via $\hat{\bSig}_t+0.01\bar{v}_t\bI$ as the window slides, where $\bar{v}_t$ is the average residual variance in the estimation block. It uses the same calibration
procedure as the proposed sliding-window methods, and thus
differs from them only in that it is graph agnostic.
For the \emph{online} setting, we run the following two baselines. (iv) \texttt{MultiDimSPCI-O} uses a ridge-regularized sample covariance matrix
estimated once from an initial block of residuals and kept fixed, and updates
the threshold by quantile tracking. 
(v) \texttt{RecursiveCov} uses the regularized covariance
$\hat\bSig_t+0.01\bar{v}\bI$, where $\hat\bSig_t$ is updated according to the
recursions~\eqref{eq:online_center}--\eqref{eq:online_cov}~\cite{welford1962note}.
In other words, it is Algorithm~\ref{alg:online} with $\rho=0$,
i.e., without graph information.
Both baselines track the score threshold as in Algorithm~\ref{alg:online}.

The proposed methods are denoted by \texttt{GraphAdd-W} and
\texttt{GraphMult-W} in the sliding-window setting, and \texttt{GraphAdd-O} and \texttt{GraphMult-O} in the online setting.

\noindent\textbf{Evaluation metrics.} We evaluate all methods in terms of the empirical long-run coverage (Coverage) and the average log-volume per node (Log-vol/node), given by

\begin{equation*}
    \mathrm{Coverage}
    = \frac{1}{|\cT_{\mathrm{eval}}|}
    \sum_{t\in\cT_{\mathrm{eval}}}
    \mathds{1}\{\by_t\in\cC_t\},
\end{equation*}
\begin{equation*}
    \text{Log-vol/node}
    = \frac{1}{N|\cT_{\mathrm{eval}}|}
    \sum_{t\in\cT_{\mathrm{eval}}}
    \log\operatorname{Vol}(\cC_t),
\end{equation*}
where $\cT_{\mathrm{eval}}$ is the set of evaluation time indices. Smaller regions are better, provided that the empirical coverage is close to the nominal level 
$1-\alpha$.
\vspace{2pt}

\begin{figure}[t]
\centering
\includegraphics[width=\columnwidth]{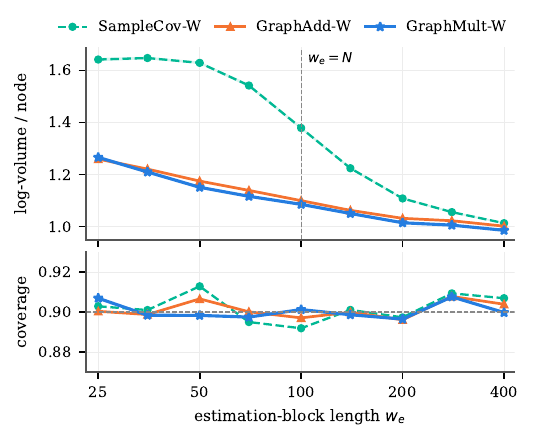}
\caption{The sliding-window setting. (top) Per-node log-volume and (bottom) empirical coverage versus estimation-block length. With comparable empirical coverage, the graph-aware shapes yield markedly smaller regions.}\label{fig:e1}
\vspace{-4pt}
\end{figure}
\noindent\textbf{Parameter selection.} Throughout, we 
set $\sigma^2=\tr(\hat\bSig_t)/N$.
In the sliding-window setting, we select $(\beta,\rho)$ in each window by minimizing the estimated log-volume at the target coverage. The estimation block $\cW_t^{\rm e}$ is partitioned into two disjoint consecutive subsets
using a $2:1$ split. The first is used to compute $\bK_\theta$,
and the second to compute the $(1-\alpha)$-quantile $\hat q_\theta$ of the corresponding
scores. Specifically, we select
\begin{equation}\label{eq:param_selection}
\theta_t=\operatorname*{arg\,min}_{\beta,\rho}
\left\{\frac{N}{2}\log\hat q_\theta+\frac{1}{2}\log\det\bK_\theta\right\},
\end{equation}
from the grids $\beta\in\{0,0.25,0.5,1,2,4,8\}$ and
$\rho\in\{0.05,0.2,0.5,0.8,0.95,1\}$, while fixing $\sigma^2$ in $\theta=(\sigma^2,\beta,\rho)$. 

In the online setting, $\theta$ is selected
in the same way, but only once, on an initial block of the residual sequence, and then kept fixed. This block is also used to initialize the residual mean and covariance estimates. The initial block lengths are specified in Section \ref{ssec:real_data}. For the real-data experiments, we set $\nu=0.01$ for all methods employing recursive
covariance estimation, and all online methods track the log non-conformity score~\eqref{eq:logscore} with a constant step
size $\gamma_t=0.05$.

\subsection{Experiments on Synthetic Data}
\label{sec:expt-syn}

\noindent\textbf{Data and base model.} We generate a random geometric graph $\cG$ with $N=100$ nodes placed
uniformly at random in the unit square, where two nodes are connected if their Euclidean distance
is below $0.2$. Let $\bL$ be its normalized Laplacian. The graph signals follow the
moving average process $\by_t=\bh_t+0.9\,e^{-0.5\bL}\bh_{t-1}$, where $\bh_t=\bSig^{1/2}\bxi_t$ and
the vectors $\bxi_t$ are independent over time with i.i.d.\ Student's $t$ entries having five
degrees of freedom scaled to unit variance. The covariance $\bSig=\bD_\Sigma^{1/2}\bR\bD_\Sigma^{1/2}$
has heterogeneous node variances, drawn from a log-normal distribution. The correlation matrix $\bR$ is obtained by normalizing $(\bI+3\bL)^{-2}+0.03\bV\bV^\top$ to unit diagonal, where
$\bV\in\mathbb{R}^{N\times5}$ has i.i.d.\ standard Gaussian entries. The base model $\cM$ is the pooled
graph autoregressive filter $\hat{\by}_t=\hat\bF\by_{t-1}$, with $\hat\bF=\hat a\bI+\hat b\bS$. The filter coefficients are obtained by ridge regression on an independent series of $40{,}000$ observations, and subsequently kept fixed. Since each residual $\by_t-\hat\bF\by_{t-1}$ depends only on $\bh_t$, $\bh_{t-1}$, and $\bh_{t-2}$, the residuals are
$2$-dependent, i.e., $m=2$.
\vspace{2pt}

\noindent\textbf{Coverage and efficiency.}
We consider the sliding-window setting with $N=100$, $w_e\in\{25,50,100,200,400\}$, $w_c=100$, and $g=3$, and
evaluate each method on $2000$ test points in each of $40$ independent trials. We compare the
graph-aware shapes with the graph agnostic counterpart \texttt{SampleCov-W}. All methods yield comparable empirical coverage, as can be seen in Fig.~\ref{fig:e1}(bottom) and is consistent with Theorem~\ref{thm:window}(a). The graph-aware shapes, however, yield markedly smaller regions particularly when $w_e<N$ as shown in Fig.~\ref{fig:e1}(top),
reducing the excess log-volume per node by more than half for
$w_e=25$ and $w_e=50$. The gap narrows as $w_e$ grows, which is in agreement with the bias--variance trade-off in Theorem~\ref{thm:window}(c), i.e.,
graph-aware regularization reduces
the variance term at the cost of a bias, which pays off when $w_e$ is small.
\vspace{2pt}
\begin{figure}[t]
\centering
\includegraphics[width=\columnwidth]{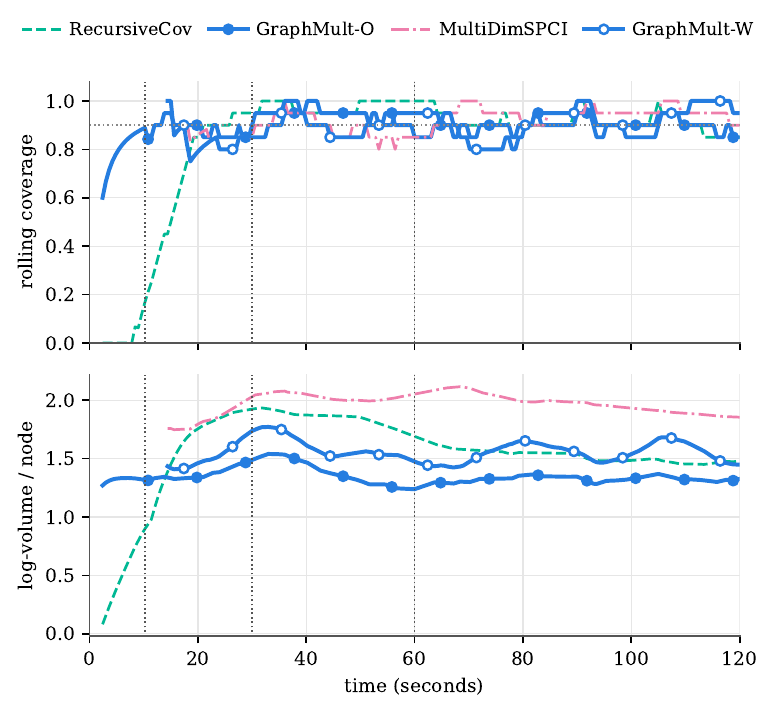}
\caption{(top) Rolling coverage and (bottom) per-node log-volume under drifting node variances. The drift level changes at $10$, $30$ and $60$\,s indicated by the dotted lines. For readability, only \texttt{GraphMult-W} and \texttt{GraphMult-O} are shown among the
proposed methods. All methods achieve close to nominal coverage, with \texttt{GraphMult-O} consistently yielding the smallest regions.}\label{fig:drift}
\end{figure}
\noindent\textbf{Distributional drift.} We retain the aforementioned data model but introduce time-varying node variances, keeping the correlation matrix $\bm{R}$ fixed. Specifically, $\bm{\Sigma}_t = \bm{D}_t^{1/2}\bm{R}\bm{D}_t^{1/2}$, with
$\bm{D}_t = \operatorname{diag}
(\bm{v}_0 \circ \exp(s_t\bm{\phi}))$,
where $\bm{v}_0$ contains the initial node variances drawn from a log-normal distribution, and $\bm{\phi}$ has i.i.d.\ standard Gaussian entries. The drift intensity $s_t=\nabla_t/8$ evolves according to
$\nabla_{t+1}=\nabla_t+(1-e^{-\Delta t/\tau})(\mu_t-\nabla_t)$, with $\nabla_0=0$, $\Delta t=0.6$\,s, and $\tau=5$\,s. Over the $200$-step sequence, the target $\mu_t$, initially
zero, switches to $5$, $8$, and $3$ at $10$, $30$, and
$60$\,s, respectively, inducing gradual changes in the
node variances. The forecaster is trained on $40{,}000$
stationary observations and remains fixed.
Because the series is short (200 steps) and the distribution changes quickly, we use $\nu=0.05$ and $\gamma_t=0.2$ in this experiment  with $\theta$
selected using the first $20$ residuals for the online
methods and using $w_e=w_c=20$ for the sliding-window methods.

Fig.~\ref{fig:drift} reports the rolling coverage over $20$ steps and
the per-node log-volume. Following the initial transient,
all methods achieve coverage close to the nominal level,
with \texttt{GraphMult-O} consistently yielding the smallest
regions. The short memory length ($1/\nu=20$) relative to
the signal dimension ($N=100$) makes recursive covariance
estimation susceptible to noise, which graph-aware
regularization helps mitigate. 

\subsection{Experiments on Real Data}\label{ssec:real_data}

\noindent\textbf{Datasets and base models.} We use five graph time series datasets~\cite{li2018dcrnn,rozemberczki2021pgt},
namely, METR-LA, PEMS-BAY, Chickenpox Hungary, WikiMaths, and MontevideoBus. METR-LA and PEMS-BAY are traffic forecasting benchmarks that contain traffic speeds recorded every five minutes by $207$ loop
detectors on highways in Los Angeles County and by $325$ sensors in the San Francisco Bay Area,
respectively. Edge weights are given by a thresholded Gaussian kernel of the road-network distance between sensors. Chickenpox Hungary contains weekly case counts in $20$ Hungarian counties, with edges joining neighboring counties. WikiMaths contains daily visits to hyperlinked Wikipedia pages on mathematics, and
MontevideoBus contains hourly passenger inflow at bus stops linked along bus lines. Dataset statistics are given in Table~\ref{tab:data}.
\begin{table}[t]
\centering
\caption{Dataset statistics. Number of nodes $N$ and testing time steps $T$.}
\label{tab:data}
\footnotesize
\setlength{\tabcolsep}{2.5pt}
\begin{tabular}{lccccc}
\toprule
 & Chickenpox & WikiMaths & Montevideo & PEMS-BAY & METR-LA \\
\midrule
$N$ & 20  & 1068 & 675 & 325   & 207  \\
$T$ & 521 & 731  & 744 & 10419 & 6850 \\
\bottomrule
\end{tabular}
\vspace{-4pt}
\end{table}
We employ two base forecasting models. For the traffic datasets, we use STAEformer~\cite{liu2023spatio}, a spatiotemporal transformer. For the remaining datasets, we employ a pooled graph autoregressive
predictor $\hat\by_t=\sum_{l\in\mathcal{L}}(a_l\bI+b_l\bS)\by_{t-l}+c\mathbf{1}$, with lag sets
$\mathcal{L}=\{1,2,3,4\}$ (Chickenpox), $\{1,2,3,7,14\}$ (WikiMaths) and $\{1,2,3,24,48\}$ (MontevideoBus). Filter coefficients are fitted by ridge regression.
For each dataset, all methods
use the same forecaster and hence the same residuals; differences in the results are due
to the prediction regions alone. Since the dependence order $m$ of the residuals is unknown, we use $g=1$ (consecutive blocks). 
\vspace{2pt}

\begin{table*}[t]
\centering
\caption{Coverage and per-node log-volume (lower is better)
at target coverage $1-\alpha=0.90$, averaged over five runs.
Bold indicates the smallest volume within each block among
methods whose empirical coverage is at least $0.88$.}
\label{tab:main}
\scriptsize
\setlength{\tabcolsep}{2.5pt}
\resizebox{\textwidth}{!}{
\begin{tabular}{cl*{10}{c}}
\toprule
& & \multicolumn{2}{c}{WikiMaths}
& \multicolumn{2}{c}{PEMS-BAY}
& \multicolumn{2}{c}{MontevideoBus}
& \multicolumn{2}{c}{METR-LA}
& \multicolumn{2}{c}{Chickenpox} \\
\cmidrule(lr){3-4}
\cmidrule(lr){5-6}
\cmidrule(lr){7-8}
\cmidrule(lr){9-10}
\cmidrule(lr){11-12}
& Method
& Coverage & Log-vol./node
& Coverage & Log-vol./node
& Coverage & Log-vol./node
& Coverage & Log-vol./node
& Coverage & Log-vol./node \\
\midrule

\multirow{5}{*}{\rotatebox[origin=c]{90}{
    \shortstack{Sliding\\window}}}
& \texttt{Box}
& 0.903 & 2.840
& 0.900 & 3.399
& 0.899 & 6.757
& 0.900 & 3.891
& 0.907 & 1.887 \\

& \texttt{MultiDimSPCI}
& 0.902 & 1.510
& 0.901 & 2.060
& 0.910 & 2.443
& 0.901 & 2.065
& 0.891 & 1.485 \\

& \texttt{SampleCov-W}
& 0.906 & 1.257
& 0.900 & 2.140
& 0.911 & 2.146
& 0.899 & 1.934
& 0.902 & 1.553 \\

& \texttt{GraphAdd-W} (proposed)
& 0.903 & 1.041
& 0.900 & 1.926
& 0.911 & \textbf{1.851}
& 0.899 & \textbf{1.755}
& 0.890 & \textbf{1.451} \\

& \texttt{GraphMult-W} (proposed)
& 0.905 & \textbf{0.935}
& 0.900 & \textbf{1.890}
& 0.901 & 2.586
& 0.899 & 2.044
& 0.898 & 1.492 \\

\midrule

\multirow{4}{*}{\rotatebox[origin=c]{90}{Online}}
& \texttt{MultidimSPCI-O}
& 0.889 & 1.504
& 0.899 & 2.058
& 0.862 & 2.340
& 0.897 & 2.053
& 0.882 & 1.405 \\

& \texttt{RecursiveCov}
& 0.925 & 1.448
& 0.899 & 2.097
& 0.899 & 2.380
& 0.899 & 1.862
& 0.894 & 1.334 \\

& \texttt{GraphAdd-O} (proposed)
& 0.903 & 1.003
& 0.900 & 1.830
& 0.908 & 1.851
& 0.901 & 1.641
& 0.891 & 1.322 \\

& \texttt{GraphMult-O} (proposed)
& 0.899 & \textbf{0.876}
& 0.900 & \textbf{1.674}
& 0.905 & \textbf{1.813}
& 0.900 & \textbf{1.555}
& 0.893 & \textbf{1.308} \\

\bottomrule
\end{tabular}
}
\end{table*}
\vspace{-4pt}
\begin{table*}[t]
\centering
\caption{Coverage and per-node log-volume (lower is better)
at target coverage $1-\alpha=0.95$, averaged over five runs.
Bold indicates the smallest volume within each block among
methods whose empirical coverage is at least $0.935$.}
\label{tab:main-alpha05}
\scriptsize
\setlength{\tabcolsep}{2.5pt}
\resizebox{\textwidth}{!}{
\begin{tabular}{cl*{10}{c}}
\toprule
& & \multicolumn{2}{c}{WikiMaths}
& \multicolumn{2}{c}{PEMS-BAY}
& \multicolumn{2}{c}{MontevideoBus}
& \multicolumn{2}{c}{METR-LA}
& \multicolumn{2}{c}{Chickenpox} \\
\cmidrule(lr){3-4}
\cmidrule(lr){5-6}
\cmidrule(lr){7-8}
\cmidrule(lr){9-10}
\cmidrule(lr){11-12}
& Method
& Coverage & Log-vol./node
& Coverage & Log-vol./node
& Coverage & Log-vol./node
& Coverage & Log-vol./node
& Coverage & Log-vol./node \\
\midrule

\multirow{5}{*}{\rotatebox[origin=c]{90}{
    \shortstack{Sliding\\window}}}
& \texttt{Box}
& 0.949 & 3.192
& 0.950 & 3.622
& 0.951 & 7.707
& 0.949 & 4.080
& 0.954 & 2.184 \\

& \texttt{MultiDimSPCI}
& 0.952 & 1.626
& 0.950 & 2.190
& 0.956 & 2.563
& 0.951 & 2.205
& 0.949 & 1.817 \\

& \texttt{SampleCov-W}
& 0.952 & 1.329
& 0.950 & 2.254
& 0.958 & 2.260
& 0.950 & 2.034
& 0.956 & 1.846 \\

& \texttt{GraphAdd-W} (proposed)
& 0.952 & 1.117
& 0.950 & 2.047
& 0.957 & \textbf{1.983}
& 0.949 & \textbf{1.849}
& 0.952 & \textbf{1.750} \\

& \texttt{GraphMult-W} (proposed)
& 0.958 & \textbf{1.026}
& 0.950 & \textbf{2.004}
& 0.953 & 3.008
& 0.950 & 2.154
& 0.952 & 1.786 \\

\midrule

\multirow{4}{*}{\rotatebox[origin=c]{90}{Online}}
& \texttt{MultidimSPCI-O}
& 0.937 & 1.559
& 0.949 & 2.227
& 0.908 & 2.433
& 0.947 & 2.186
& 0.937 & 1.502 \\

& \texttt{RecursiveCov}
& 0.963 & 1.548
& 0.949 & 2.238
& 0.938 & 2.505
& 0.949 & 1.983
& 0.935 & 1.459 \\

& \texttt{GraphAdd-O} (proposed)
& 0.953 & 1.055
& 0.950 & 2.008
& 0.951 & \textbf{1.964}
& 0.951 & 1.755
& 0.940 & 1.451 \\

& \texttt{GraphMult-O} (proposed)
& 0.951 & \textbf{0.949}
& 0.950 & \textbf{1.832}
& 0.943 & 1.969
& 0.950 & \textbf{1.674}
& 0.936 & \textbf{1.444} \\

\bottomrule
\end{tabular}
}
\end{table*}

\noindent\textbf{Coverage and efficiency.}  Tables~\ref{tab:main} and~\ref{tab:main-alpha05} report empirical coverage 
and per-node log-volume at nominal levels of $90\%$ and $95\%$, averaged 
over five runs with initial blocks spanning $5$--$15\%$ (traffic) and 
$36$--$44\%$ (other datasets) of the data. The graph-aware methods attain 
near-nominal coverage, with at least one construction yielding the 
smallest regions in each configuration. The largest gains are on 
WikiMaths, where \texttt{GraphMult-W} reduces the dimension-normalized 
volume, $\mathrm{Vol}(\cC_t)^{1/N}$, by $43.7\%$ and $45.1\%$ relative 
to \texttt{MultiDimSPCI}, and \texttt{GraphMult-O} by $43.6\%$ and 
$45.1\%$ relative to \texttt{RecursiveCov}, respectively.  
Across all datasets, the online methods yield regions no larger than 
their sliding-window counterparts, as recursive shape estimation 
incorporates recent residuals up to $t-1$, unlike the windowed estimate 
based on residuals at least $w_c+1$ steps old.
\vspace{2pt}

\noindent\textbf{Contribution of the graph.} For the sliding-window setting, Table~\ref{tab:window} compares \texttt{GraphAdd-W}
and \texttt{GraphMult-W} with \texttt{SampleCov-W} on PEMS-BAY for different estimation block lengths $w_e$ with $w_c=300$. While all methods achieve empirical coverage close to the nominal level, the graph-aware methods consistently yield smaller prediction regions. The reduction in dimension-normalized volume relative to \texttt{SampleCov-W} is most pronounced at $w_e=200$ ($46.2\%$) and decreases to $9.9\%$ at $w_e=1000$. This is consistent with Theorem~1(c), whose variance term decays
as $1/w_e$, suggesting that the benefits of graph-aware regularization diminish as more residuals become available.
\vspace{2pt}

\begin{figure}[t]
    \centering  \includegraphics[width=0.9\columnwidth]{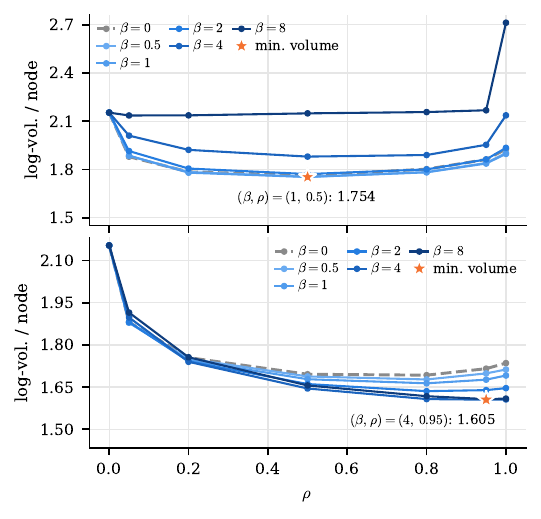}
    \caption{Sensitivity to the hyper-parameters $(\beta,\rho)$ of (top) \texttt{GraphAdd-O} and (bottom) \texttt{GraphMult-O} on PEMS-BAY at $1-\alpha=0.9$. The empirical coverage remains near 0.9 for all cases. The dashed curve ($\beta=0$) uses no graph information, and the star marks the smallest volume.}
    \label{fig:online_sensitivity}
    \vspace{-4pt}
\end{figure}

\noindent\textbf{Sensitivity to shape parameters.} Fig.~\ref{fig:online_sensitivity} depicts the effect
of $\beta$ and $\rho$ on \texttt{GraphAdd-O} and \texttt{GraphMult-O}'s regions for PEMS-BAY.
The empirical coverage remains at about $0.9$ for all configurations, whereas the volume
varies considerably. For \texttt{GraphAdd-O}, the smallest regions are attained at $(\beta,\rho)=(1,0.5)$. 
For \texttt{GraphMult-O}, the smallest volume is attained at
$(\beta,\rho)=(4,0.95)$. Both improve on $\beta=0$ (no graph), so that the gain is due
to the graph rather than to regularization. The coverage insensitivity to $\theta$ is
expected, since Theorem~\ref{thm:online}(a) holds for any shape, and $\theta$ only affects the volume.

\begin{table}[t]
\centering
\caption{coverage($1-\alpha=0.9$) / per-node
log-volume versus the estimation-block length $w_e$ for PEMS-BAY, $w_c=300$.  Smallest volume per column in bold.}
\label{tab:window}
\scriptsize
\setlength{\tabcolsep}{2.5pt}
\resizebox{\columnwidth}{!}{
\begin{tabular}{lccccc}
\toprule
Method & $w_e=50$ & $w_e=100$ & $w_e=200$ & $w_e=300$ & $w_e=1000$ \\
\midrule
\texttt{SampleCov-W} & 0.901 / 2.257 & 0.900 / 2.432 & 0.900 / 2.526 & 0.900 / 2.327 & 0.900 / 1.907 \\
\texttt{GraphAdd-W} & 0.901 / \textbf{1.919} & 0.901 / \textbf{1.915} & 0.901 / \textbf{1.907} & 0.901 / 1.884 & 0.900 / 1.858 \\
\texttt{GraphMult-W} & 0.901 / 2.012 & 0.901 / 1.997 & 0.900 / 1.916 & 0.900 / \textbf{1.820} & 0.900 / \textbf{1.803} \\
\bottomrule
\end{tabular}
}
\end{table}

\section{Conclusions}\label{sec:conclusions}

We developed a graph-aware conformal prediction framework to construct ellipsoidal prediction regions for graph time series. Leveraging additive and multiplicative perturbation models, we incorporated graph structure into residual covariance estimation to derive two graph-aware non-conformity scores that result in efficient prediction regions. The sliding-window and online formulations accommodate different residual availability regimes, offering finite-sample coverage bounds under temporal dependence and distribution shift in the former, and long-run coverage with graph-dependent convergence constants in the latter. The shape-error analysis reveals how graph structure alleviates estimation uncertainty when residual observations are scarce and facilitates adaptation to evolving residual statistics. These theoretical insights are substantiated by experiments on both synthetic and real-world data, underscoring the merits of exploiting graph structure to enhance prediction-region efficiency subject to a coverage requirement. Future work includes non-ellipsoidal graph-aware regions, joint multi-step prediction, learning the graph from data and online adaptation of the graph-aware parameters and innovation weights under drift.

\section*{Acknowledgment}
\vspace{-2pt}
ChatGPT and Claude AI were used to assist with manuscript editing and coding the simulations. 


\FloatBarrier
\vspace{-4pt}
\appendix

\subsection{Proof of Theorem~\ref{thm:window}}\label{ssec:app_A}

\noindent\textbf{Proof of Claim (a).} Let $k=\lceil(1-\alpha)(w_c+1)\rceil$. By
construction, $\by_t\in\cC_t(\alpha) \Leftrightarrow s_t\leq q_t$, where $q_t$ is the $k$-th
smallest calibration score. If $k>w_c$, then $q_t=+\infty$ and the claim holds trivially, so let
$k\leq w_c$. We proceed in five steps.

Due to the $m$-dependence assumption and with $g\geq m+1$, the calibration and test residuals are jointly independent of the estimation block. 
Hence, given $\cF_t^{\rm e}$, the test score $s_t$ is independent of the calibration scores
$\{s_i\}_{i\in\cW_t^{\rm c}}$. 

Since $q_t$ is a function of the calibration scores, then $\Prob(s_t>q_t\,|\,\cF_t^{\rm e},\{s_i\}_{i\in\cW_t^{\rm c}})=1-F_t(q_t)$, and by the tower property we have
$
\Prob(s_t>q_t\,|\,\cF_t^{\rm e})=\E\big[1-F_t(q_t)\,\big|\,\cF_t^{\rm e}\big].
$
Let $\hat{F}_c(x)=\frac{1}{w_c}\sum_{i\in\cW_t^{\rm c}}\ind\{s_i\leq x\}$ be the empirical distribution function of the calibration scores. Adding and subtracting $\hat{F}_c(q_t)$ and
$F_{\rm c}(q_t)$ to $1-F_t(q_t)$, we obtain
\begin{multline*}
1-F_t(q_t)=\big(1-\hat{F}_c(q_t)\big)+\big(\hat{F}_c(q_t)-F_{\rm c}(q_t)\big)\\
+\big(F_{\rm c}(q_t)-F_t(q_t)\big).
\end{multline*}
The second term is at most $D:=\sup_x|\hat{F}_c(q_t)-F_{\rm c}(x)|$. The third term is at most $\dtv(F_{\rm c},F_t)$ as it is the difference
between the probabilities that the calibration and test scores assign to the event $(-\infty,q_t]$. Since $q_t$ is the $k$-th smallest calibration score, at least $k$
calibration scores do not exceed $q_t$, so $\hat{ F}_c(q_t)\geq k/w_c\geq(1-\alpha)(w_c+1)/w_c\geq1-\alpha$. Therefore,
\begin{equation*}
1-F_t(q_t)\leq\alpha+D+\dtv(F_{\rm c},F_t).
\end{equation*}

Next, we will derive an upper bound on the expected value of $D$ given $\cF_t^e$. Let us partition $\cW_t^{\rm c}$ into the residue sets
$\mathcal{I}_j=\{i\in\cW_t^{\rm c}:i\equiv j\ (\mathrm{mod}\ m+1)\}$, $j=0,\ldots,m$, of sizes $n_j$,
discarding empty sets. Note that the indices in the same class differ by at least $m+1$. Thus, by $m$-dependence, the residuals in each set are mutually independent. Given $\cF_t^{\rm e}$, the scores in
$\mathcal{I}_j$ are thus i.i.d.\ with distribution function $F_{\rm c}$. Let $\hat F_j$ be their
empirical distribution function. The Dvoretzky--Kiefer--Wolfowitz inequality, which provides a bound on the worst case distance of an empirically determined CDF from its associated population CDF,  
gives \[\Prob(\sup_x|\hat F_j(x)-F_{\rm c}(x)|>\epsilon\,|\,\cF_t^{\rm e})\leq2e^{-2n_j\epsilon^2},\] for
$\epsilon>0$. Since $\E[Z]=\int_0^\infty\Prob(Z>\epsilon)\,d\epsilon$ for any nonnegative random variable $Z$, we have
\begin{equation*}
\E\Big[\sup_x|\hat F_j(x)-F_{\rm c}(x)|\,\Big|\,\cF_t^{\rm e}\Big]\leq\int_0^\infty2e^{-2n_j\epsilon^2}\,d\epsilon
=\sqrt{\frac{\pi}{2n_j}}.
\end{equation*}
Further, since ${\hat F}_c=\sum_j\frac{n_j}{w_c}\hat F_j$, the triangle inequality leads to
$D\leq\sum_j\frac{n_j}{w_c}\sup_x|\hat F_j(x)-F_{\rm c}(x)|$. Taking conditional expectations and
using the Cauchy--Schwarz inequality, $\sum_j\sqrt{n_j}\leq\sqrt{(m+1)\sum_jn_j}=\sqrt{(m+1)w_c}$, we get
\begin{equation*}
\E[D\,|\,\cF_t^{\rm e}]\leq\sqrt{\frac{\pi}{2}}\,\frac{1}{w_c}\sum_j\sqrt{n_j}\leq\sqrt{\frac{\pi(m+1)}{2w_c}}.
\end{equation*}

Since $F_{\rm c}$ and $F_t$ are determined by $\cF_t^{\rm e}$, we have

\begin{equation*}
\Prob(s_t>q_t\,|\,\cF_t^{\rm e})\leq\alpha+\sqrt{\frac{\pi(m+1)}{2w_c}}+\dtv(F_{\rm c},F_t).
\end{equation*}
Taking expectation over $\cF_t^{\rm e}$, then~\eqref{eq:dependent} follows. \hfill$\qed$\vspace{2pt}

\noindent\textbf{Proof of Claim (b).} We adapt the proof in~\cite{angelopoulos2023gentle} to our setting and provide it here for self-containment.  When $m=0$, the calibration and test residuals are independent of each other and of the estimation block. They are also identically distributed, so their
scores are exchangeable given $\cF_t^{\rm e}$. Let $\tilde q$ be the $k$-th smallest of the $w_c+1$
calibration and test scores. If $s_t>q_t$, the $k$ calibration scores not exceeding $q_t$ are
smaller than $s_t$, so $\tilde q\leq q_t<s_t$. If $s_t\leq q_t$, at most $k-1$ scores are strictly
smaller than $s_t$, so $\tilde q\geq s_t$. Hence $s_t>q_t$ if and only if $s_t>\tilde q$. Since
$\tilde q$ is a symmetric function of the scores, exchangeability implies that
$\Prob(s_t>\tilde q\,|\,\cF_t^{\rm e})=\Prob(s_i>\tilde q\,|\,\cF_t^{\rm e})$ for every
$i\in\cW_t^{\rm c}$. Averaging over the $w_c+1$ scores, we have
\begin{align*}
\Prob(s_t>q_t\,|\,\cF_t^{\rm e})={}&\frac{1}{w_c+1}\,\E\left[\sum_{j\in\cW_t^{\rm c}\cup\{t\}}\ind\{s_j>\tilde q\}\,\Big|\,\cF_t^{\rm e}\right]\\
\leq{}&\frac{w_c+1-k}{w_c+1}\leq\alpha,
\end{align*}
since at most $w_c+1-k$ scores exceed the $k$-th smallest one. If the scores are almost surely
distinct, exactly $w_c+1-k$ of them do, so
$\Prob(s_t\leq q_t\,|\,\cF_t^{\rm e})=k/(w_c+1)\leq1-\alpha+1/(w_c+1)$. Taking expectations completes
the proof. \hfill$\qed$\vspace{2pt}

\noindent\textbf{Proof of Claim (c).} Let $\hat\bR=\bD_\Sigma^{-1/2}\hat\bSig\bD_\Sigma^{-1/2}
=\frac{1}{w_e}\sum_i\bz_i\bz_i^\top$, so that $\E[\hat\bR]=\bR$. Recall $\bK_\theta = \bT_\theta \circ \hat\bSig - \bP_\theta$ and since Hadamard products commute with diagonal matrices, we have
\begin{multline*}
\bD_\Sigma^{-1/2}(\bK_\theta-\bSig)\bD_\Sigma^{-1/2}=(\bT_\theta-\bJ)\circ\bR\\
+\bD_\Sigma^{-1/2}\bP_\theta\bD_\Sigma^{-1/2}+\bT_\theta\circ(\hat\bR-\bR).
\end{multline*}
The first two terms are deterministic and the last has zero mean, so the expected squared
Frobenius norm is the squared bias plus $\sum_{a,b}[\bT_\theta]_{ab}^2\mathrm{Var}(\hat R_{ab})$.
Moreover, $\mathrm{Var}(\hat R_{ab})=\frac{1}{w_e^2}\sum_{i,j}\mathrm{Cov}(z_{i,a}z_{i,b},z_{j,a}z_{j,b})$,
where the terms with $|i-j|>m$ vanish by $m$-dependence and the others are at most $v_{ab}$ by the
Cauchy--Schwarz inequality. Since each $i$ has at most $2m+1$ indices $j$ with $|i-j|\leq m$,
$\mathrm{Var}(\hat R_{ab})\leq(2m+1)v_{ab}/w_e$ with equality $v_{ab}/w_e$ for $m=0$.\hfill$\qed$

\subsection{Proof of Theorem~\ref{thm:online} and Corollary~\ref{cor:invertible}}\label{ssec:app_B}

\noindent\textbf{Proof of Claim~(a).} The proof follows~\cite{angelopoulos2024decaying} and is included
for completeness. Since $\bc_{t-1}$ is a convex combination of $\mathbf{0}$ and past residuals, we have $\|\bc_{t-1}\|_2\leq B$ and $\|\bvareps_t-\bc_{t-1}\|_2\leq2B$. Since $\lambda_{\min}(\bK_{t-1})\geq\pi_{\min}$,
$0\leq s_t\leq4B^2/\pi_{\min}$ and $\varphi$ is increasing, then 
$0\leq\varphi(s_t)\leq\varphi(4B^2/\pi_{\min})=\bar\varphi$.

We show by induction that $q_t\in[-\gamma_1,\bar\varphi+\gamma_1]$.
If $q_t\in[0,\bar\varphi]$, then $|q_{t+1}-q_t|\leq\gamma_t\leq\gamma_1$. If $q_t>\bar\varphi$, then
$\varphi(s_t)\leq\bar\varphi<q_t$, so $\err_t=0$ and $q_{t+1}=q_t-\gamma_t\alpha\in(\bar\varphi-\gamma_1,q_t)$.
If $q_t<0$, then $\varphi(s_t)\geq0>q_t$, so $\err_t=1$ and
$q_{t+1}=q_t+\gamma_t(1-\alpha)\in(q_t,\gamma_1)$. In all cases, $q_{t+1}\in[-\gamma_1,\bar\varphi+\gamma_1]$.

Let $M=\bar\varphi+\gamma_1$. 
By~\eqref{eq:online_threshold}, $\err_t-\alpha=(q_{t+1}-q_t)/\gamma_t$, so
\begin{align*}
\sum_{t=1}^{T}(\err_t-\alpha)=\frac{q_{T+1}}{\gamma_T}&-\frac{q_1}{\gamma_1}+\sum_{t=2}^{T}q_t\Big(\frac{1}{\gamma_{t-1}}-\frac{1}{\gamma_t}\Big).
\end{align*}
Since $\{\gamma_t\}$ is nonincreasing, $1/\gamma_t-1/\gamma_{t-1}\geq0$, and the magnitude of the
right-hand side is at most
$M/\gamma_T+M/\gamma_1+M(1/\gamma_T-1/\gamma_1)=2M/\gamma_T$. Dividing by $T$
gives~\eqref{eq:longrunbound}.\hfill$\qed$\vspace{2pt}

\noindent\textbf{Proof of Claim (b).} 
Because $\bc_t$ and
$\hat\bSig_t$ in~\eqref{eq:weighted_moments} are equivariant and invariant under a common shift of all residuals, respectively, we may assume $\bmu=\mathbf{0}$. Write $\omega_i=\omega_{t,i}$.
Since $\sum_i\omega_i=1$, \eqref{eq:weighted_moments} simplifies to
$\hat\bSig_t=\sum_{i=1}^t\omega_i\bvareps_i\bvareps_i^\top-\bc_t\bc_t^\top$. Let
$\widetilde\bSig_i=\bD_t^{-1/2}\bSig_i\bD_t^{-1/2}$, so that $\widetilde\bSig_t=\bR_t$ and
$\E[\bz_i\bz_i^\top]=\widetilde\bSig_i$. Also, let $\bar\bz_t=\bD_t^{-1/2}\bc_t=\sum_i\omega_i\bz_i$. Since
Hadamard products commute with diagonal scaling and $\bJ\circ\bR_t=\bR_t$, then
\begin{multline*}
\bD_t^{-1/2}(\bK_t-\bSig_t)\bD_t^{-1/2}\\
=\underbrace{(\bT_\theta-\bJ)\circ\bR_t+\bD_t^{-1/2}(\bP_\theta+\lambda\bI)\bD_t^{-1/2}}_{\text{bias}}\\
+\underbrace{\bT_\theta\circ\sum_{i=1}^t\omega_i\big(\bz_i\bz_i^\top-\widetilde\bSig_i\big)}_{\text{noise}}
+\underbrace{\bT_\theta\circ\sum_{i=1}^t\omega_i\big(\widetilde\bSig_i-\bR_t\big)}_{\text{lag}}\\
-\underbrace{\bT_\theta\circ\bar\bz_t\bar\bz_t^\top}_{\text{centering}}.
\end{multline*}
To obtain \eqref{eq:tracking}, we bound the expected Frobenius norm of each term and invoke the triangle inequality.

\emph{Noise.} By Jensen's inequality and since the noise term has zero mean, 
the square root of its expected squared norm 
equals
$\sum_{a,b}[\bT_\theta]_{ab}^2\mathrm{Var}\big(\sum_i\omega_iY_{i,ab}\big)$, with $Y_{i,ab}=[\bz_i]_a[\bz_i]_b$. Since $\mathrm{Var}(Y_{i,ab})\leq v_{ab}$, then
$|\mathrm{Cov}(Y_{i,ab},Y_{j,ab})|\leq v_{ab}|\mathrm{Corr}(Y_{i,ab},Y_{j,ab})|$. Using
$\omega_i\omega_j\leq(\omega_i^2+\omega_j^2)/2$, the symmetry in $i$ and $j$, and~\eqref{eq:summable}, we get
\begin{align*}
\mathrm{Var}\Big(\sum_i\omega_iY_{i,ab}\Big)&\leq v_{ab}\sum_i\omega_i^2\sum_j\big|\mathrm{Corr}(Y_{i,ab},Y_{j,ab})\big|\\
&\leq\kappa\,v_{ab}\|\bomega_t\|_2^2,
\end{align*}
which gives the second term of~\eqref{eq:tracking}.

\emph{Lag.} Since the entries of $\bT_\theta$ lie in $[0,1]$,
$\|\bT_\theta\circ\bA\|_F\leq\|\bA\|_F$. By the drift assumption and the triangle inequality,
$\|\widetilde\bSig_i-\bR_t\|_F\leq(t-i)\delta$, so the lag is at most
$\delta\sum_i\omega_i(t-i)=\delta\ell_t$.

\emph{Centering.} The norm of the centering term is at most
$\|\bar\bz_t\bar\bz_t^\top\|_F=\|\bar\bz_t\|_2^2$. Let $s_{i,a}=[\widetilde\bSig_i]_{uu}$. Since the
$\bz_i$ have zero mean, $\E\|\bar\bz_t\|_2^2=\sum_a\sum_{i,j}\omega_i\omega_j\,\E\big([\bz_i]_a[\bz_j]_a\big)$,
where each term is at most
$|\mathrm{Corr}([\bz_i]_a,[\bz_j]_a)|\,\omega_i\omega_j\sqrt{s_{i,a}s_{j,a}}$ and
$\omega_i\omega_j\sqrt{s_{i,a}s_{j,a}}\leq(\omega_i^2s_{i,a}+\omega_j^2s_{j,a})/2$. As before,
\eqref{eq:summable} gives
$\E\|\bar\bz_t\|_2^2\leq\kappa\sum_i\omega_i^2\tr(\widetilde\bSig_i)\leq\kappa N\tau_t\|\bomega_t\|_2^2$. \hfill$\qed$\vspace{2pt}

\noindent\textbf{Proof of Corollary~\ref{cor:invertible}.}  Since $e^{-\beta\bL}\succeq c\bI$ and the diagonal
entries of $\bD_\beta=\diag(e^{-\beta\bL})$ are at most one,
$\bC_\beta=\bD_\beta^{-1/2}e^{-\beta\bL}\bD_\beta^{-1/2}\succeq c\,\bD_\beta^{-1}\succeq c\bI$. For
$\bK_{\theta,\rm a}$, since $(1-\rho)\hat\bSig_t\succeq\mathbf{0}$, then
$\bK_{\theta, \rm a}\succeq\lambda\bI+\rho\sigma^2\bC_\beta\succeq(\lambda+\rho c\,\sigma^2)\bI$. For $\bK_{\theta, \rm m}$,
the Hadamard product of the positive semidefinite matrices $\bC_\beta-c\bI$ and $\hat\bSig_t$ is
positive semidefinite, so $\bC_\beta\circ\hat\bSig_t\succeq c\,\bI\circ\hat\bSig_t\succeq
c\min_u[\hat\bSig_t]_{aa}\bI$, and
$\bK_{\theta, \rm m}\succeq\lambda\bI+\rho\,\bC_\beta\circ\hat\bSig_t\succeq(\lambda+\rho c\min_u[\hat\bSig_t]_{uu})\bI$.
 Finally, $\bar\varphi=\log(1+4B^2/(N\pi_{\min}))$ by Claim~(a), and plugging $\pi_{\min}=\lambda+\rho c\,\sigma^2$ gives~\eqref{eq:phibar_graph}.\hfill$\qed$

\vspace{-3pt}
\bibliographystyle{IEEEtran}
\bibliography{refs}

\end{document}